\documentclass[onefignum,onetabnum]{siamart171218}

\usepackage{amsfonts}
\usepackage{amssymb}
\usepackage{mathtools}
\usepackage{graphicx}
\usepackage{caption}
\usepackage{booktabs}
\usepackage{array}
\usepackage{enumitem}
\usepackage{placeins}
\usepackage{float}
\usepackage{algpseudocode}
\usepackage{adjustbox}
\usepackage[noadjust]{cite}

\graphicspath{{./results/}}
\numberwithin{equation}{section}
\makeatletter
\newenvironment{sthm}[1]{\par\addvspace{1ex plus .25ex minus .1ex}\refstepcounter{theorem}%
  \noindent\hspace*{\parindent}{\normalfont\scshape #1\ \thetheorem.}\ \itshape\ignorespaces}%
  {\par\addvspace{1ex plus .25ex minus .1ex}}
\newenvironment{sproof}{\par\addvspace{1ex plus .25ex minus .1ex}%
  \noindent\hspace*{\parindent}{\normalfont\itshape Proof.}\ \ignorespaces}%
  {\ifhmode\unskip\nobreak\hfill\proofbox\par\else\hfill\proofbox\par\fi\addvspace{1ex plus .25ex minus .1ex}}
\makeatother

\headers{Differentiable 3D quantum transport beyond potentials}{Eshwar R A and Shreyus Goutham Kumar}

\title{Differentiable 3D Quantum Transport Beyond Potentials\thanks{This research was conducted as part of the Quantum and Nano Devices Laboratory (QuaNaD), PES University (EC-Campus).}}

\author{Eshwar R A\thanks{Department of Computer Science and Engineering, PES University, Bengaluru, India
		(\email{eshwarra5@gmail.com}).}
	\and Shreyus Goutham Kumar\thanks{Department of Electronics and Communication Engineering, PES University,
		Bengaluru, India (\email{shreyasgouatham@pes.edu}).}}

\newcommand{\R}{\mathbb{R}}

\newcommand{\diag}{\operatorname{diag}}

\newcommand{\tr}{\operatorname{tr}}

\newcommand{\argmin}{\operatorname*{arg\,min}}
\newcommand{\Id}{\mathrm{I}}                    
\newcommand{\eu}{\mathrm{e}}                    
\newcommand{\iu}{\mathrm{i}}                    
\newcommand{\wh}[1]{\widehat{#1}}
\renewcommand{\Re}{\operatorname{Re}}
\renewcommand{\Im}{\operatorname{Im}}
\newcommand{\adj}[1]{\overline{#1}}             
\newcommand{\ceil}[1]{\lceil #1\rceil}
\newcommand{\Nx}{N_x}
\newcommand{\SiO}{SiO$_2$}
\newcommand{\etad}{\eta_{\mathrm{dev}}}
\newcommand{\etal}{\eta_{\mathrm{lead}}}
\newcommand{\code}[1]{\texttt{#1}}

\begin{document}

\maketitle

\begin{abstract}
The design variables of a nanoscale electron device are mostly material and geometric: layer thicknesses, alloy compositions and
cross-sections. Gradient-based design therefore needs derivatives of the transmission with respect to these quantities, whereas
existing differentiable transport solvers act on potentials or tight-binding matrix elements in one, two or atomistic dimensions.
We develop a three-dimensional finite-volume NEGF solver whose transmission is differentiated exactly, as a discrete model, with
respect to the effective-mass field, the cell widths and interface positions, the lead parameters and the device--lead coupling.
Leads whose mass varies across the cross-section are solved exactly and differentiated through Stein equations that diagonalise in a
transverse basis. The recursive adjoints need $16\times$ less memory than automatic differentiation, and all derivatives agree with
finite differences. In a resonant-tunnelling nanowire, optimising interface positions outperformed composition-only optimisation in
all 20 paired runs. Code and data are available at \url{https://github.com/eshwarRA/diff-negf-3d}.
\end{abstract}



\section{Introduction}
\label{sec:intro}

Resonant-tunnelling diodes, nanowire transistors and electron energy filters operate through the interference of electron waves, and
their characteristics are fixed by a small number of nanometre-scale choices: barrier thicknesses, the positions of heterointerfaces,
alloy compositions and the cross-section of the conducting channel. These choices are still made largely by hand, through physical
intuition and parameter sweeps. In photonics and structural mechanics the corresponding step has long been automated. Adjoint-based
inverse design optimises thousands of variables at once using exact gradients \cite{bendsoe2003,molesky2018}. The present work
develops the analogous capability for three-dimensional electron transport in which materials and geometry, rather than
potentials alone, are the design variables.

Most targets for such devices are expressed through the transmission $T(E)$, the probability, summed over transverse channels, that
an electron injected at energy $E$ from the left contact leaves through the right one; the current then follows from the Landauer
formula \cite{datta1995}. In the non-equilibrium Green's function (NEGF) formalism \cite{datta1995,caroli1971}, a device described by a
parameter vector $p$ is represented by a finite Hamiltonian $H(p)$, and the two semi-infinite contacts, the leads, enter through the
energy-dependent self-energies $\Sigma_L(E;p)$ and $\Sigma_R(E;p)$:
\begin{equation}
  \begin{aligned}
  &T(E;p)=\tr\!\big[\Gamma_L\,G\,\Gamma_R\,G^H\big],\qquad
  G=\big[E\,\Id-H(p)-\Sigma_L(E;p)-\Sigma_R(E;p)\big]^{-1},\\
  &\Gamma_{L,R}=\iu(\Sigma_{L,R}-\Sigma_{L,R}^H).
  \end{aligned}
  \label{eq:intro_T}
\end{equation}
Here $G$ is the retarded Green's function and $\Gamma_{L,R}$ describe the coupling of the device to each lead; Section~\ref{sec:problem}
introduces all of these objects. Fitting a target spectrum $T^\star(E)$ at energies $E_k$ is then the minimisation problem
\begin{equation}
  \begin{aligned}
  &p^\star=\argmin_p J(p),\qquad J(p)=\frac1K\sum_{k=1}^K\big(T(E_k;p)-T^\star(E_k)\big)^2,\\
  &\nabla_pJ=\frac2K\sum_{k=1}^K\big(T(E_k;p)-T^\star(E_k)\big)\,\frac{\partial T(E_k;p)}{\partial p}.
  \end{aligned}
  \label{eq:intro_inverse}
\end{equation}
The quantity that has to be derived is therefore the sensitivity $\partial T/\partial p$ with respect to every parameter the designer
controls. Finite differences require two additional solves per parameter and become impractical beyond a few dozen variables. The
adjoint, or reverse-mode, approach \cite{griewank2008} yields the complete gradient at roughly the cost of one additional solve,
independent of the number of parameters, but it must be derived for the specific discrete model.

For the electrostatic potential this derivation has long been available. The potential of a cell enters only the corresponding
diagonal element of $H$, and the derivative of $T$ with respect to it is a product of Green's-function elements, the
Gasparian--Christen--B\"uttiker sensitivity \cite{gcb1996}. Material and geometric parameters behave differently. The effective mass
and the size of a cell enter $H$ nonlinearly, through the kinetic couplings to neighbouring cells, the interface conditions and the
volume normalisation, and they also enter the self-energies $\Sigma(E;p)$ through the leads and the device--lead coupling. A
potential-based gradient does not account for any of these dependences.

Earlier work on differentiable transport falls into three groups (Table~\ref{tab:position}). The first treats continuum models in one
dimension. Adjoint methods for layered 1D devices date back to Levi and Rosen \cite{levi2010} and were extended with transfer matrices
\cite{morales2018}; a general transfer-matrix adjoint has been applied to the electrode voltages of a quasi-1D electron filter
\cite{morrison2024}, and forward-mode automatic differentiation (AD) has been used for 1D inverse problems in quantum transport
\cite{williams2023}. The open-source solver \code{diff-negf} \cite{diffnegf}, on which this work builds, differentiates the NEGF
transmission of a 1D effective-mass device with respect to its potential profile by reverse-mode AD and checks the gradients against
finite differences. The second group treats tight-binding (TB) models. Zhouyin \emph{et al.} \cite{zhouyin2023} applied AD to the
recursive Green's function algorithm, used an implicit derivative for the lead surface Green's function and differentiated with respect
to TB matrix elements. In two dimensions, AD has been used to design onsite potentials \cite{hirasaki2024}, and Hou \emph{et al.}
\cite{hou2026} derived an adjoint for the transmission of a 2D TB device and used it to optimise eight gate voltages of a
$24\times6$-site energy filter. The third group consists of three-dimensional forward solvers. Full 3D NEGF for nanowire transistors with
a control-volume discretisation was reported by Martinez \emph{et al.} \cite{martinez2007}, a space-averaged finite-volume formulation
for material interfaces was introduced by Mosallanejad, Chiu and Dou \cite{mosallanejad2025}, and recursive solvers continue to be
developed \cite{svizhenko2002,dinapoli2026}. None of these 3D solvers provides derivatives.

\begin{table}[htbp]
\centering\normalsize
\caption{What is differentiated in prior work and in this work. ``Device'' means Hamiltonian elements or potentials,
``lead'' means electrode parameters through the surface Green's function, ``geometry/material'' means cell widths,
interface positions and effective-mass fields of a discretised continuum model, and ``coupling'' means the contact
face coefficients and surface layer between device and lead.}
\label{tab:position}
\setlength{\tabcolsep}{4pt}
\begin{adjustbox}{max width=\textwidth}\begin{tabular}{@{}llllccc@{}}
\toprule
Work & Model & Dim. & Device & Lead & Geom./material & Coupling \\
\midrule
\cite{levi2010,morales2018,morrison2024} & transfer matrix & 1D & $U$, voltages & -- & -- & -- \\
\cite{williams2023} & FD + QTBM & 1D & $U$ (shape params.) & -- & -- & -- \\
\cite{zhouyin2023} & TB NEGF & atomistic & TB elements & implicit & -- & -- \\
\cite{hirasaki2024,hou2026} & TB scattering & 2D & onsite, gate voltages & -- & -- & -- \\
\cite{martinez2007,mosallanejad2025} & FV NEGF & 3D & -- & -- & -- & -- \\
\textbf{This work} & FV NEGF & 3D & $U$ & exact, implicit & $\checkmark$ & $\checkmark$ \\
\end{tabular}\end{adjustbox}
\end{table}

The differentiable approaches therefore operate either in reduced dimension or on the matrix elements of a TB Hamiltonian, and their
design variables are potentials, voltages or matrix elements. To our knowledge, no published implementation combines verified
gradients with respect to (i)~the spatially varying effective-mass field, (ii)~the finite-volume mesh geometry and interface positions,
(iii)~the lead parameters and (iv)~the device--lead coupling of a 3D continuum effective-mass NEGF model.

\begin{figure}[tbp]
  \centering
  \includegraphics[width=\textwidth]{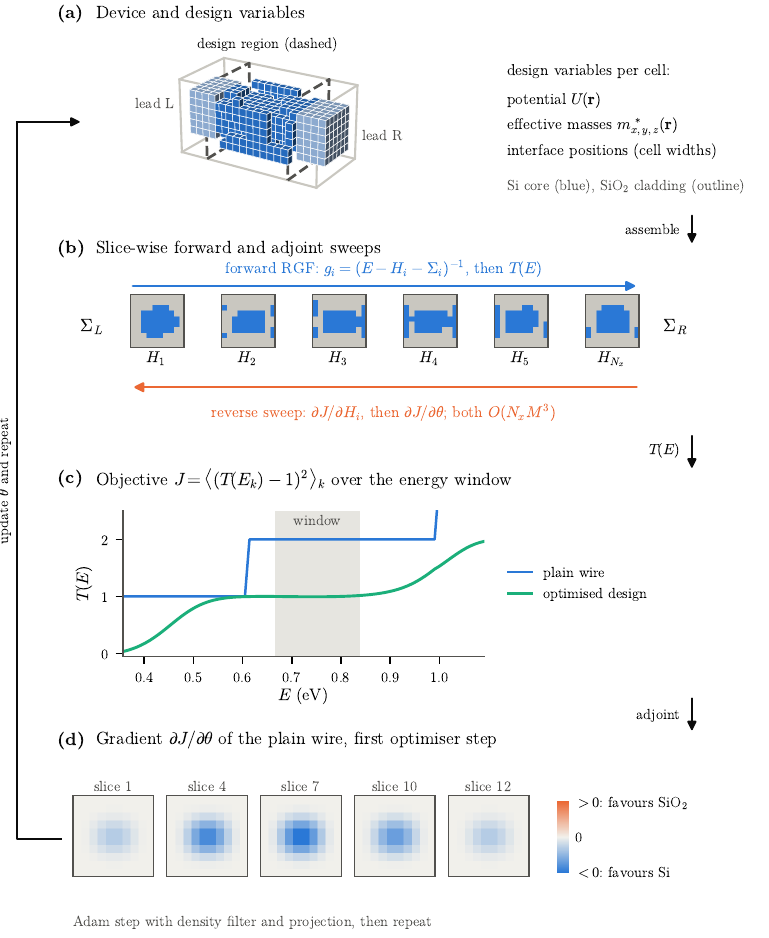}
  \caption{Overview of the method. (a) A 3D device between two semi-infinite leads, with the design variables $\theta$ defined
  per cell; shown is the best design of the Si/SiO$_2$ mode-filter study (Section~\ref{sec:results}). (b) The finite-volume
  Hamiltonian is partitioned into transverse slices $H_i$; a forward recursive Green's function sweep with lead self-energies
  $\Sigma_{L,R}$ gives $T(E)$, and a reverse sweep returns $\partial J/\partial H_i$ for every slice, from which the derivatives with
  respect to all entries of $\theta$ follow. (c) The objective $J$ measures the deviation of $T(E)$ from a single open channel over the
  energy window; computed transmission of the plain wire and of the optimised design. (d) Computed derivative of $J$ with respect to
  the density variables of the plain wire at the first optimiser step, shown on five slices of the design region; the update then
  modifies the device in (a).}
  \label{fig:overview}
\end{figure}

Extending a 1D differentiable solver to this setting raises problems that do not arise in one dimension. Variable masses and moving
interfaces must be discretised so that current is conserved, and the resulting Hamiltonian depends nonlinearly on them. The problem size
excludes dense inversion and makes the memory of automatic differentiation the limiting resource. The leads become multichannel and, for
core--shell wires, heterogeneous across the cross-section, so their self-energies have no closed form; and the contact layer is in
general not a periodic continuation of the lead. Section~\ref{sec:obstacles} states these difficulties precisely. The paper addresses
them as follows.
\begin{enumerate}[leftmargin=*,itemsep=2pt,topsep=2pt]
\item Section~\ref{sec:problem} restates the 1D model of \code{diff-negf} \cite{diffnegf}, formulates the 3D design problem and identifies
  five obstacles to a direct extension.
\item Section~\ref{sec:model3d} develops a cell-centred finite-volume model with spatially varying, direction-dependent masses on
  non-uniform meshes and derives exact derivatives of its transmission with respect to the mass field, the cell widths (and hence
  interface positions), the potential, the lead parameters and the device--lead coupling. Two components are needed for this: exact
  surface Green's functions for leads whose mass varies across the cross-section, differentiated through Stein equations that diagonalise
  in a transverse basis and remain valid for degenerate modes; and a correction for contacts whose first lead layer is not periodic.
  Finite volumes, the recursive Green's function algorithm, implicit differentiation, the potential sensitivity and the decomposition of
  a lead into 1D chains are established techniques and are credited where they are used.
\item Section~\ref{sec:implementation} describes the implementation, in which hand-written recursive adjoints, compact storage and
  segment checkpointing \cite{griewank2000} reduce the gradient memory to $16\times$ below that of automatic differentiation for 256 slices
  of 256 cells.
\item Section~\ref{sec:results} verifies every derivative class against finite differences computed with an independent solver, reports
  measured memory and run time, reconstructs published 3D finite-volume NEGF examples \cite{mosallanejad2025}, and presents two 3D design
  studies with pre-specified protocols and ablations. In the resonant-tunnelling study, optimising interface positions through the
  geometry derivatives gave better designs than optimising composition alone in all 20 paired runs (median paired ratio of the objective
  3.3), at a fraction of the cost of finite differences. The exact mass derivatives, although verified, changed the designs only
  negligibly in both studies.
\end{enumerate}
Figure~\ref{fig:overview} summarises the workflow on the mode-filter study of Section~\ref{sec:results}.
\noindent Section~\ref{sec:discussion} discusses the limitations and future work, Section~\ref{sec:code} describes the code and data, and
Section~\ref{sec:conclusion} concludes.

\section{Problem formulation: from the 1D model to 3D}
\label{sec:problem}

This section summarises the physical model and the numerical tools on which the rest of the paper relies, so that the derivations can be
followed without recourse to the cited literature. Table~\ref{tab:notation} lists the principal symbols.

\begin{table}[htbp]
\centering\normalsize
\caption{Main symbols.}
\label{tab:notation}
\begin{tabular}{@{}ll@{}}
\toprule
$E$ & electron energy (eV) \\
$m_x,m_y,m_z$ & effective mass along each axis (units of $m_0$) \\
$\gamma_a=\hbar^2/(2m_0m_a)$ & inverse-mass coefficient (eV\,nm$^2$) \\
$U$ & band-edge potential (eV) \\
$\Delta x_i,\Delta y_j,\Delta z_k$ & cell widths (nm) \\
$V_p$ & volume of cell $p$ \\
$\tau_{pq}$ & flux coefficient of the face between cells $p,q$ \\
$p$ & vector of all design parameters \\
$\Nx$, $M$ & number of slices along $x$; cells per slice \\
$H_i$, $B_i$ & Hamiltonian block of slice $i$; coupling of slices $i,i{+}1$ \\
$\Sigma_{L,R}$ & lead self-energies ($M\times M$) \\
$\Gamma_{L,R}$ & lead broadening, $\iu(\Sigma-\Sigma^H)$ \\
$G$, $X$ & Green's function; its corner block $G_{0,\Nx-1}$ \\
$g_s$ & surface Green's function of a lead \\
$T(E)$ & transmission \\
$\adj Y$ & adjoint of $Y$: sensitivity of the loss $L$ to $Y$ \\
\bottomrule
\end{tabular}
\end{table}

\subsection{Coherent transport in the effective-mass approximation}

Near the conduction-band minimum of a semiconductor, an electron propagates as a free particle with an effective mass $m^*$ that
depends on the material and, in anisotropic crystals such as silicon, on the direction of motion. The material also fixes the band-edge
energy, which acts as a potential $U(\mathbf r)$; both quantities are discontinuous at heterointerfaces. The appropriate single-band
equation is the divergence-form Schr\"odinger equation \cite{bendaniel1966}
\begin{equation}
  -\nabla\cdot\big(\Gamma(\mathbf r)\nabla\psi\big) + U(\mathbf r)\psi = E\psi,\qquad
  \Gamma=\diag(\gamma_x,\gamma_y,\gamma_z),\quad \gamma_a=\frac{\hbar^2}{2m_0 m_a(\mathbf r)}.
  \label{eq:bdd}
\end{equation}
Placing the mass between the two derivatives ensures that $\psi$ and the normal flux $\gamma_a\,\partial_a\psi$ are continuous across an
interface (the BenDaniel--Duke conditions \cite{bendaniel1966}), so that the probability current is conserved. In one dimension this is easy
to see: integrating $-\frac{d}{dx}\big(\gamma\frac{d\psi}{dx}\big)+U\psi=E\psi$ over a small interval $[x_0-\epsilon,x_0+\epsilon]$ around an interface
and letting $\epsilon\to0$ gives
\[
  \gamma\frac{d\psi}{dx}\Big|_{x_0^-}=\gamma\frac{d\psi}{dx}\Big|_{x_0^+},
\]
because the terms $U\psi$ and $E\psi$ are bounded and contribute nothing in the limit. The slope of $\psi$ therefore jumps at the interface,
but the product of the inverse mass and the slope does not. Any discretisation used
for design has to retain this property. We consider diagonal, axis-aligned mass tensors, which describe the conduction-band valleys of the
Si and GaAs systems studied here.

\paragraph{Open systems and self-energies} A transport device is connected at $x=0$ and $x=L$ to semi-infinite leads. After
discretisation the device has finitely many unknowns, whereas each lead has infinitely many; the latter can nevertheless be eliminated
exactly. Let $H_D$ be the device Hamiltonian, $H_{\rm lead}$ the lead Hamiltonian and $W$ the coupling between them. The Schr\"odinger equation
of the combined system, split into device and lead unknowns, reads
\[
  \begin{pmatrix} E-H_D & -W\\ -W^H & E-H_{\rm lead}\end{pmatrix}
  \begin{pmatrix}\psi_D\\ \psi_{\rm lead}\end{pmatrix}=\begin{pmatrix}0\\ 0\end{pmatrix}.
\]
The second row gives $\psi_{\rm lead}=(E-H_{\rm lead})^{-1}W^H\psi_D$; inserting this into the first row leaves an equation for the device
unknowns alone, $\big(E-H_D-W(E-H_{\rm lead})^{-1}W^H\big)\psi_D=0$. Since only the surface layer of the lead touches the device, only the
surface block of $(E-H_{\rm lead})^{-1}$ is needed, and the device Hamiltonian is augmented by
\begin{equation}
  \Sigma(E)=W\,g_s(E)\,W^H,\qquad g_s=\big[(E+\iu0^+)\Id-H_{\rm lead}\big]^{-1}_{\text{surface block}}.
  \label{eq:selfenergy}
\end{equation}
The surface Green's function $g_s$ is the response of the isolated semi-infinite lead at its surface layer, and the infinitesimal
$+\iu0^+$ selects the retarded solution, i.e.\ waves propagating away from the device. The self-energy is therefore non-Hermitian, and its
anti-Hermitian part $\Gamma=\iu(\Sigma-\Sigma^H)$ gives the rate of escape into the lead.

\paragraph{Transmission} With both leads included, the retarded Green's function of the device is
$G(E)=[E\Id-H-\Sigma_L-\Sigma_R]^{-1}$ and the transmission follows from the Caroli formula \cite{caroli1971,datta1995},
Eq.~\eqref{eq:intro_T}. When the device is partitioned into slices $0,\dots,\Nx-1$ along the transport direction $x$, the self-energies act
only on the first and last slices, and Eq.~\eqref{eq:intro_T} requires only the corner block $X=G_{0,\Nx-1}$, which propagates an electron from
the first to the last slice:
\begin{equation}
  T(E)=\tr\!\big[\Gamma_L\,X\,\Gamma_R\,X^H\big].
  \label{eq:T}
\end{equation}
Equation~\eqref{eq:T} can be read from right to left: $\Gamma_L$ describes how electrons are injected from the left lead into the first slice,
$X$ carries them to the last slice, $\Gamma_R$ describes their escape into the right lead, and $X^H$ is the complex conjugate amplitude that turns
an amplitude into a probability. The trace sums over all transverse channels. In 1D every block is a number and Eq.~\eqref{eq:T} reduces to
$T=\Gamma_L\Gamma_R|X|^2$.

\subsection{The 1D model of \code{diff-negf}}
\label{sec:1d}

The solver \code{diff-negf} \cite{diffnegf} discretises the 1D form of Eq.~\eqref{eq:bdd} with a constant mass $m$ on a uniform grid of
spacing $a$. With the hopping energy $t_0=\hbar^2/(2m_0ma^2)$, the Hamiltonian is tridiagonal,
\begin{equation}
  H_{jj}=2t_0+U_j,\qquad H_{j,j\pm1}=-t_0,\qquad j=1,\dots,N.
  \label{eq:h1d}
\end{equation}
Each lead continues the same chain to infinity at constant potential $U_{\rm lead}$. A plane wave $\psi_j=\eu^{\iu kja}$ solves the lead equation
when $E=U_{\rm lead}+2t_0-2t_0\cos ka$, which fixes the wave number $k$ for a given energy. The surface Green's function follows from the
observation that removing the first site of a semi-infinite chain leaves an identical semi-infinite chain. Eliminating that remainder, as above,
gives the scalar equation $g_s=1/(E-U_{\rm lead}-2t_0-t_0^2g_s)$, i.e.\ the quadratic $t_0^2g_s^2-(E-U_{\rm lead}-2t_0)g_s+1=0$. Its two roots are
$-\eu^{\pm\iu ka}/t_0$; the root $g_s=-\eu^{\iu ka}/t_0$ describes a wave leaving the device, and $\Sigma=t_0^2g_s$ gives
\begin{equation}
  \Sigma(E)=-t_0\,\eu^{\iu ka},\qquad \cos ka=1-\frac{E-U_{\rm lead}}{2t_0},
  \label{eq:sigma1d}
\end{equation}
with the branch of $\eu^{\iu ka}$ chosen such that $\Im\Sigma\le0$. The transmission reduces to the scalar $T=\Gamma_L\Gamma_R|G_{1N}|^2$. The
design variables are the potential values $U_j$, and $\partial T/\partial U_j$ is computed by reverse-mode AD in PyTorch \cite{paszke2019}
through a dense inversion of the $N\times N$ system, verified against finite differences and used for the inverse design of potential
profiles. For $N$ of a few hundred this approach is both simple and efficient.

\subsection{The 3D design problem}

In three dimensions the device is a box partitioned into $\Nx\times N_y\times N_z$ rectangular cells, with $M=N_yN_z$ cells per slice. The
design parameters are
\begin{equation}
  p=\big(\underbrace{\Delta x,\Delta y,\Delta z}_{\text{geometry}},\ \underbrace{m_x,m_y,m_z}_{\text{materials}},\
  \underbrace{U}_{\text{potential}},\ \underbrace{\Delta x_L,\,m_{x,L},m_{y,L},m_{z,L},\,U_L}_{\text{each lead}}\big),
  \label{eq:params}
\end{equation}
where the mass and potential fields carry one value per cell and the lead fields one value per cross-section cell. Design quantities such
as an alloy composition or a material density (Sec.~\ref{sec:design}) map cell by cell onto $(m_x,m_y,m_z,U)$, and a layer thickness maps
onto cell widths. The task is to evaluate $T(E;p)$ together with its exact derivative with respect to every component of $p$, at a cost of a
few forward solves and with affordable memory.

\subsection{Obstacles to a direct extension}
\label{sec:obstacles}

Extending Eqs.~\eqref{eq:h1d}--\eqref{eq:sigma1d} to three dimensions encounters five obstacles. The first two concern the discrete model,
the third the size of the problem and the last two the leads.
\begin{enumerate}[leftmargin=*,label=\textbf{O\arabic*}.,itemsep=2pt,topsep=2pt]
\item \textbf{Variable mass and interfaces.} The mass in \code{diff-negf} is constant. Assigning each site its own hopping,
  $t_j=\hbar^2/(2m_0m_ja^2)$, does not define a symmetric operator, because a bond between two materials requires a single value, and an
  arbitrary choice violates current conservation at the interface. The divergence form \eqref{eq:bdd} has to be discretised so that the
  flux condition holds; the mass then enters $H$ through an average over two cells (Eq.~\eqref{eq:tau}), and $\partial H/\partial m$ is no
  longer elementary.
\item \textbf{Non-uniform geometry.} Moving an interface changes cell widths, which enter the couplings through face areas and
  centre distances and the normalisation through cell volumes. An inconsistent normalisation destroys the symmetry of $H$; a consistent one
  makes each matrix element depend on several widths.
\item \textbf{Size.} A device with 256 slices of $16\times16$ cells has 65\,536 unknowns, and a dense inverse would occupy about 64\,GiB per
  energy. The recursive Green's function (RGF) algorithm (Sec.~\ref{sec:tools}) avoids this, but its differentiation by AD stores all
  intermediate blocks, so the memory again grows as $\Nx M^2$ with a large constant.
\item \textbf{Multichannel and heterogeneous leads.} The self-energy becomes an $M\times M$ matrix defined by a nonlinear matrix equation
  (Eq.~\eqref{eq:surface_eq}) that in general has no closed form, and iterative solvers are approximate and expensive to differentiate. In a
  core--shell lead the mass varies across the cross-section, so the usual decomposition into independent transverse modes no longer
  applies. The retarded solution must still be selected channel by channel, and differentiation through an eigendecomposition is unstable
  for the degenerate modes that occur in symmetric wires.
\item \textbf{Mismatched contacts.} In one dimension the device and the lead share $t_0$. In three dimensions the last device cell and the
  first lead cell can differ in width and mass, so that the first lead layer differs from all deeper layers and the self-energy of the
  periodic lead is no longer correct.
\end{enumerate}
Table~\ref{tab:obstacles} indicates where each obstacle is resolved.

\begin{table}[htbp]
\centering\normalsize
\caption{The five obstacles and where they are resolved.}
\label{tab:obstacles}
\setlength{\tabcolsep}{4pt}\small
\begin{adjustbox}{max width=\textwidth}\begin{tabular}{@{}lll@{}}
\toprule
Obstacle & Resolution & Where \\
\midrule
O1 variable mass & finite volumes with series-resistance face coefficients; derivative through Eq.~\eqref{eq:dtau} & Sec.~\ref{sec:fv}, \ref{sec:derivs} \\
O2 geometry & symmetric volume normalisation; cell-width derivatives; interface positions & Sec.~\ref{sec:fv}, \ref{sec:derivs} \\
O3 size and memory & RGF; hand-written adjoints; compact storage; checkpointing & Sec.~\ref{sec:rgf}, \ref{sec:rgfadj}, \ref{sec:implementation} \\
O4 heterogeneous leads & exact diagonal-hop lead solution; implicit (Stein) adjoint & Sec.~\ref{sec:leads}, \ref{sec:leadadj} \\
O5 mismatched contacts & exact surface-layer correction (Proposition~\ref{prop:surface}) & Sec.~\ref{sec:leads} \\
\bottomrule
\end{tabular}\end{adjustbox}
\end{table}

\subsection{Mathematical tools}
\label{sec:tools}

\paragraph{Reverse-mode differentiation \cite{griewank2008}} If a scalar loss $L$ is obtained through a sequence of intermediate quantities
$p\to y_1\to y_2\to\dots\to L$, the adjoints $\adj y=\partial L/\partial y$ can be propagated backwards from $L$ to $p$ using the local derivative of
each step. For two steps, $L=L(y_2(y_1(p)))$, the chain rule reads
\[
  \nabla_pL=\Big(\frac{\partial y_1}{\partial p}\Big)^{\!\top}\Big(\frac{\partial y_2}{\partial y_1}\Big)^{\!\top}\frac{\partial L}{\partial y_2},
\]
and evaluating the product from right to left requires only products of matrices with vectors, $\adj y_1=(\partial y_2/\partial y_1)^\top\adj y_2$ and
$\adj p=(\partial y_1/\partial p)^\top\adj y_1$, never the full Jacobians. The cost is therefore a small multiple of one forward evaluation and is
independent of the number of parameters; AD frameworks such as PyTorch automate this procedure. For a complex intermediate $Y$ we treat its real
and imaginary parts as independent real variables and collect their derivatives in one complex matrix,
$\adj Y=\partial L/\partial(\Re Y)+\iu\,\partial L/\partial(\Im Y)$. With this definition a small change $dY$ changes the real loss by
$dL=\Re\tr(\adj Y^HdY)$, which is the convention used throughout, and the gradient with respect to a real input is $\Re\adj Y$. AD stores the intermediate results required by the backward pass, which is the source of obstacle O3; an
expensive step can instead be given a hand-written adjoint with smaller storage.

\paragraph{Implicit differentiation} When a quantity $y$ is defined by an equation $F(y,p)=0$, as the surface Green's function of a lead is,
its derivative follows from the equation itself, $\partial_yF\,dy=-\partial_pF\,dp$, without differentiating the algorithm that solved it. A
scalar example: if $y$ is defined by $y^2-p=0$, then $2y\,dy=dp$ and $dy/dp=1/(2y)$, whatever method (Newton iteration, a lookup table) was used to
compute $y$. In reverse mode one solves $(\partial_yF)^\top\lambda=\adj y$ once and obtains $\adj p=-(\partial_pF)^\top\lambda$, so the adjoint
requires a single linear solve with the transpose of $\partial_yF$. Zhouyin \emph{et al.} \cite{zhouyin2023} used this approach for
TB surface Green's functions. For the leads considered here the linear equation is a Stein equation, $Y-AYB=C$: an equation for an unknown matrix $Y$ with given matrices
$A,B,C$, linear in $Y$ but not of the form ``matrix times vector''. Section~\ref{sec:leadadj} solves it in closed form.

\paragraph{The recursive Green's function algorithm \cite{lake1997,svizhenko2002,anantram2008}} If $A=E\Id-H-\Sigma$ is block tridiagonal,
block Gaussian elimination from the left yields the left-connected Green's functions $g_i$ of slices $0..i$ one slice at a time, and the corner
block $X$ is obtained as a running product. For three slices, with diagonal blocks $A_0,A_1,A_2$ and off-diagonal blocks $-B_0,-B_1$,
eliminating slice 0 replaces $A_1$ by $\mathcal S_1=A_1-B_0^HA_0^{-1}B_0$, and eliminating slice 1 then replaces $A_2$ by
$\mathcal S_2=A_2-B_1^H\mathcal S_1^{-1}B_1$; this is the recursion written in general form in Eq.~\eqref{eq:rgf}. The cost is $\Nx$ block inversions, $O(\Nx M^3)$ instead of $O(\Nx^3M^3)$, and only a few blocks
are held in memory.

\paragraph{Potential sensitivity \cite{gcb1996}} Since $G=A^{-1}$ with $A=E\Id-H-\Sigma$, differentiating $AG=\Id$ gives $dG=-G\,dA\,G=G\,dH\,G$
(for fixed $\Sigma$). The potential of cell $p$ enters $H$ only as $H_{pp}$, so $dH=dU_p\,e_pe_p^\top$ and the corner block changes by
$dX=G_{{\rm first},p}\,G_{p,\rm last}\,dU_p$. Inserting this into Eq.~\eqref{eq:T} and using $\tr[\Gamma_L\,dX\,\Gamma_RX^H]+{\rm c.c.}=2\Re\tr[\Gamma_RX^H\Gamma_L\,dX]$
gives $\partial T/\partial U_p=2\Re\big[G_{p,\rm last}\,\Gamma_R X^H\Gamma_L\,G_{{\rm first},p}\big]$, where ``first'' and ``last'' refer to the first
and last slices. This Gasparian--Christen--B\"uttiker formula is the starting point of the recursive adjoint of Sec.~\ref{sec:rgfadj}, which
extends it to the remaining parameters in Eq.~\eqref{eq:params}.

\section{The exact 3D model and its exact derivatives}
\label{sec:model3d}

This section constructs the discrete model (Secs.~\ref{sec:fv}--\ref{sec:rgf}) and then differentiates it
(Secs.~\ref{sec:derivs}--\ref{sec:rgfadj}), resolving obstacles O1--O5 in turn.

\subsection{Finite-volume discretisation (obstacles O1, O2)}
\label{sec:fv}

We use a cell-centred finite-volume (FV) discretisation \cite{eymard2000}. Each cell $p$ is a box with widths $(\Delta x_i,\Delta y_j,\Delta z_k)$,
volume $V_p$ and constant $(m_x,m_y,m_z,U)$; transport is along $x$, and cells are indexed by the slice $i$ and the transverse index
$r=j+N_yk$, giving the global index $p=iM+r$. Integrating Eq.~\eqref{eq:bdd} over a cell converts the divergence into a sum of face fluxes,
and the flux through the face shared with a neighbour $q$ is approximated by $\tau_{pq}(\psi_p-\psi_q)$ with
\begin{equation}
  \tau_{pq}=\frac{A}{d_p/\gamma_{a,p}+d_q/\gamma_{a,q}},
  \label{eq:tau}
\end{equation}
where $A$ is the face area, $a$ the axis normal to the face and $d_p,d_q$ the distances from the cell centres to the face. Equation~\eqref{eq:tau}
follows from flux continuity. Let $\psi_f$ be the (unknown) value on the face. The flux leaving cell $p$ through the face, computed on either side,
must be the same:
\[
  F=A\,\gamma_{a,p}\,\frac{\psi_p-\psi_f}{d_p}=A\,\gamma_{a,q}\,\frac{\psi_f-\psi_q}{d_q}.
\]
Solving the first equality for $\psi_p-\psi_f$ and the second for $\psi_f-\psi_q$ and adding them eliminates $\psi_f$:
$\psi_p-\psi_q=F\,(d_p/\gamma_{a,p}+d_q/\gamma_{a,q})/A$, i.e.\ $F=\tau_{pq}(\psi_p-\psi_q)$. Each half-cell acts as a resistance $d/(\gamma A)$ and the two
resistances are in series, so that $\tau_{pq}$ is a harmonic average. This form is exact for a 1D
piecewise-constant mass with the interface located on the face, and it imposes the flux-continuity condition of Sec.~\ref{sec:problem}, which
resolves O1. A Dirichlet wall ($\psi=0$) contributes $\gamma_aA/d_p$ to the diagonal entry of the adjacent cell, and a Neumann wall contributes
nothing.

The face fluxes define a symmetric matrix $K$ with $K_{pq}=-\tau_{pq}$ and $K_{pp}=\sum_{\rm faces}\tau$, and the cell-integrated equation reads
$(K+\diag(UV))\psi=E\,\diag(V)\psi$. Because the cell volumes appear on the right-hand side, this is a generalised eigenvalue problem. A symmetric
scaling converts it into a standard problem: substituting $\psi=S^{-1/2}\phi$ with $S=\diag(V)$ and multiplying from the left by $S^{-1/2}$ gives
$H\phi=E\phi$. The new unknown $\phi_p=\sqrt{V_p}\,\psi_p$ is the wave function weighted by the cell volume, so that $\sum_p|\phi_p|^2$ approximates
$\int|\psi|^2\,d\mathbf r$, and $H$ is symmetric because $K$ is. This resolves O2:
\begin{equation}
  H=S^{-1/2}\big(K+\diag(UV)\big)S^{-1/2},\qquad
  H_{pp}=U_p+\frac{K_{pp}}{V_p},\qquad H_{pq}=-\frac{\tau_{pq}}{\sqrt{V_pV_q}}.
  \label{eq:H}
\end{equation}
Since cells couple only across faces, $H$ is block tridiagonal in $x$. The diagonal blocks $H_i\in\R^{M\times M}$ contain the couplings within
slice $i$, and on an orthogonal mesh the off-diagonal blocks $B_i=H_{i,i+1}=\diag(b_i)$ are diagonal, because each cell has exactly one neighbour
in the adjacent slice.

\paragraph{Consistency with the 1D model} For a constant mass on a uniform grid of spacing $a$, so that $d_p=d_q=a/2$ and $V=Aa$,
Eq.~\eqref{eq:tau} gives $\tau=A\gamma/a$, and Eq.~\eqref{eq:H} gives $H_{pq}=-\gamma/a^2=-t_0$ and $H_{pp}=U_p+2t_0$ at interior cells. These are
exactly the matrix elements \eqref{eq:h1d} of \code{diff-negf}, so the 1D model is a special case of the 3D one.

\subsection{Leads, contacts and surface Green's functions (obstacles O4, O5)}
\label{sec:leads}

Each lead is a wire that is periodic in $x$, with one FV cell of width $\Delta x_L$ per period (principal layer). It shares the transverse mesh
and wall conditions of the device, and its masses and potential may vary over the cross-section. One period is described by the block $h_0$
and is coupled to the next by $-\diag(t)$:
\begin{equation}
  h_0=S_L^{-1/2}K_\perp S_L^{-1/2}+\diag\!\Big(\frac{2\tau_{LL}}{V_L}+U_L\Big),\qquad
  t_r=\frac{\tau_{LL,r}}{V_{L,r}}=\frac{\gamma_{x,L,r}}{\Delta x_L^2}.
  \label{eq:leadlayer}
\end{equation}
where $K_\perp$ contains the transverse faces of a lead layer and $\tau_{LL}$ is the coefficient of the face between consecutive layers.
Eliminating all layers behind the surface, as in Eq.~\eqref{eq:selfenergy}, shows that the surface Green's function of the periodic lead satisfies
\begin{equation}
  g_s=\big(E\,\Id-h_0-\alpha\,g_s\,\alpha^H\big)^{-1},
  \label{eq:surface_eq}
\end{equation}
with $\alpha=-\diag(t)$ the inter-layer coupling. The equation is the matrix version of the 1D argument of Sec.~\ref{sec:1d}: number the lead
layers $0,1,2,\dots$ from the surface; eliminating layers $1,2,\dots$ from layer 0 adds $\alpha\,g^{(1)}\alpha^H$ to its block, where $g^{(1)}$ is the
surface Green's function of the lead that starts at layer 1. Because the lead is periodic, that lead is identical to the original one, so
$g^{(1)}=g_s$. For $M=1$ it reduces to a quadratic equation whose retarded root is the 1D result \eqref{eq:sigma1d}.

\paragraph{The contact face (obstacle O5)} The face between the last device slice and the first lead layer has the coefficient
$\tau_c=A/(\tfrac12\Delta x_{\rm dev}/\gamma_{x,\rm dev}+\tfrac12\Delta x_L/\gamma_{x,L})$, which defines the coupling
$W=\diag(w)$, $w=-\tau_c/\sqrt{V_{\rm dev}V_L}$, and also enters the diagonal of the first lead layer. Unless device and lead are matched,
$\tau_c\neq\tau_{LL}$, and the first lead layer has the diagonal block $h_0+\diag(\delta)$ with $\delta=(\tau_c-\tau_{LL})/V_L$. This layer is not
a periodic layer, and $g_s$ cannot be used directly.

\begin{sthm}{Proposition}\label{prop:surface}\textup{(Surface correction)}\enspace
Let $g_s$ solve Eq.~\eqref{eq:surface_eq}. The surface Green's function of the lead whose first layer is shifted by $\diag(\delta)$ is
\begin{equation}
  g_{\rm surf}=\big(g_s^{-1}-\diag(\delta)\big)^{-1}=(\Id-g_s\diag(\delta))^{-1}g_s,
  \qquad \Sigma=W g_{\rm surf}W.
  \label{eq:surfcorr}
\end{equation}
\end{sthm}
\begin{sproof}
Order the lead layers $0,1,2,\dots$ from the contact. The semi-infinite lead Hamiltonian restricted to layers ${\ge}1$ is
identical to the periodic lead, so the Green's function of layer 1, with layers ${\ge}2$ included, is $g_s$. Eliminating
layers ${\ge}1$ from layer 0 by a Schur complement gives
$g_{\rm surf}=(z-h_0-\diag(\delta)-\alpha g_s\alpha^H)^{-1}$. Since $g_s^{-1}=z-h_0-\alpha g_s\alpha^H$, this is
$(g_s^{-1}-\diag(\delta))^{-1}=(\Id-g_s\diag(\delta))^{-1}g_s$. The device sees the lead through the contact coupling $W$, so
$\Sigma=Wg_{\rm surf}W^H$, and $W$ is real diagonal.
\end{sproof}
Compared with a lead truncated explicitly after 1500 layers,
Eq.~\eqref{eq:surfcorr} is exact to $10^{-10}$, whereas the uncorrected formula is in error by more than $10^{-3}$ in $\Sigma$ for a mismatched
contact. We have not found this correction stated for FV contacts in the literature.

\paragraph{Solution of the surface equation} Three solvers are used.
(i)~\emph{Decimation} \cite{lopezsancho1985} doubles the effective length of the lead at each iteration until the coupling to the bulk
vanishes. It applies to any lead but requires a small artificial broadening, and its accuracy decreases with $M$ (Sec.~\ref{sec:verif}).
(ii)~\emph{Mode space} applies when the lead mass along $x$ is uniform, so that all $t_r$ equal a common value $t$. Diagonalising
$h_0=V\diag(\varepsilon)V^\top$ decouples Eq.~\eqref{eq:surface_eq} into $M$ independent 1D chains with the closed-form solution of Sec.~\ref{sec:1d},
$g_\nu=[w-\sqrt{w^2-4t^2}]/(2t^2)$, where $w=E-\varepsilon_\nu$ and the root with $|tg_\nu|\le1$ is taken. This construction is standard.
(iii)~The \emph{diagonal-hop solver} applies to any orthogonal FV lead, including core--shell leads whose $x$-mass varies across the cross-section,
for which (ii) fails because $\diag(t)$ is not a multiple of $\Id$. The idea is to rescale the unknowns so that the coupling becomes the identity.
Write $T=\diag(t)=\mathcal S^2$ with $\mathcal S=\diag(\sqrt t)$, and note that $\alpha g\alpha^H=TgT$. Substituting
$g=\mathcal S^{-1}\gamma\,\mathcal S^{-1}$ into $g^{-1}=E-h_0-TgT$ gives
\[
  \mathcal S\gamma^{-1}\mathcal S=E-h_0-\mathcal S\gamma\,\mathcal S
  \quad\Longrightarrow\quad
  \gamma^{-1}=\mathcal S^{-1}(E-h_0)\mathcal S^{-1}-\gamma,
\]
after multiplying by $\mathcal S^{-1}$ on both sides. (Here $\gamma$ denotes the rescaled Green's function, not the inverse-mass coefficient
$\gamma_a$.) With the real symmetric matrix $\mathcal K=\mathcal S^{-1}(h_0-E)\mathcal S^{-1}=Q\diag(\kappa)Q^\top$, Eq.~\eqref{eq:surface_eq} becomes
$\gamma+\gamma^{-1}+\mathcal K=0$. This equation is diagonal in the eigenbasis $Q$, so that $\gamma=Q\diag(\gamma_j)Q^\top$ with
\begin{equation}
  \gamma_j^2+\kappa_j\gamma_j+1=0,\qquad
  \begin{cases}
  |\kappa_j|>2: & |\gamma_j|<1\ \text{(decaying channel)},\\
  |\kappa_j|<2: & \Im\gamma_j<0\ \text{(propagating, outgoing)}.
  \end{cases}
  \label{eq:diaghop}
\end{equation}
The choice of root in Eq.~\eqref{eq:diaghop} follows from the product of the two roots of the quadratic, which is 1. If $|\kappa_j|>2$ both roots
are real, one inside and one outside the unit circle; the one inside describes a wave that decays away from the device. If $|\kappa_j|<2$ the
roots are $\eu^{\pm\iu\theta}$ on the unit circle, two waves travelling in opposite directions, and the condition $\Im\gamma_j<0$ selects the one
leaving the device, exactly as the $+\iu0^+$ prescription does. For $M=1$ this reduces to Eq.~\eqref{eq:sigma1d} with $\kappa=2\cos ka$ and
$\gamma=-\eu^{\iu ka}$. The solver gives the exact $E+\iu0^+$ limit, requires one real symmetric
eigendecomposition per energy and no artificial broadening, and attains surface-equation residuals ${\le}1.5\times10^{-14}$. As a forward
construction it is again a decomposition into 1D chains, after a diagonal rescaling, and we do not regard it as new. Its derivative, derived in
Sec.~\ref{sec:leadadj}, is what makes heterogeneous leads differentiable (obstacle O4).

\subsection{Transmission and the recursive Green's function (obstacle O3)}
\label{sec:rgf}

The imaginary part of the energy is split into $\etal>0$, used only inside decimation, and $\etad\ge0$, added to the device energy. We set
$\etad=0$ by default, because a finite $\etad$ biases $T$ linearly (Sec.~\ref{sec:verif}). With
$A_i=E\Id-H_i-\delta_{i0}\Sigma_L-\delta_{i,\Nx-1}\Sigma_R$, the RGF recursion reads
\begin{equation}
  \begin{aligned}
  &\mathcal S_0=A_0,\quad g_i=\mathcal S_i^{-1},\quad \mathcal S_{i}=A_{i}-B_{i-1}^Hg_{i-1}B_{i-1},\\
  &X=g_0B_0\,g_1B_1\cdots g_{\Nx-2}B_{\Nx-2}\,\mathcal S_{\Nx-1}^{-1},
  \end{aligned}
  \label{eq:rgf}
\end{equation}
and $T$ follows from Eq.~\eqref{eq:T}. Here $g_i$ is the Green's function of slices $0..i$ evaluated at slice $i$, and $X$ is accumulated as a
running product, so that the forward pass stores $O(1)$ blocks. Because $B_i$ is diagonal, the products $B^Hg\,B$ and $PB$ reduce to row and
column scalings. Each energy requires $\Nx$ LU factorisations of $M\times M$ matrices, and energies are processed in batches.

\subsection{Exact derivatives: definition and the assembly chain (O1, O2)}
\label{sec:derivs}

\paragraph{Meaning of ``exact''} Throughout the paper, \emph{exact derivatives} are derivatives of the finite-dimensional discrete model of
Secs.~\ref{sec:fv}--\ref{sec:rgf} with respect to the parameters \eqref{eq:params}, computed to rounding error. The model class consists of
orthogonal tensor-product meshes, diagonal axis-aligned mass tensors and $x$-periodic leads with one cell per principal layer. These derivatives
are not continuum shape derivatives for arbitrary 3D geometries, and they do not remove the discretisation error of the model. Under mesh
refinement they converge to the continuum derivative, which we verify for a 1D mass step (Table~\ref{tab:verif}).

\paragraph{Dependence of the Hamiltonian on the parameters} The potential enters only $\diag(H_i)$, with $\partial H_{pp}/\partial U_p=1$. Masses
and widths enter through Eq.~\eqref{eq:tau} and the normalisation \eqref{eq:H}. With $\gamma=\hbar^2/(2m_0m)$, so that
$\partial\gamma/\partial m=-\gamma/m$, the face coefficient has the derivatives
\begin{equation}
  \frac{\partial\tau_{pq}}{\partial\gamma_{a,p}}=\frac{\tau_{pq}^2\,d_p}{A\,\gamma_{a,p}^2},\qquad
  \frac{\partial\tau_{pq}}{\partial d_p}=-\frac{\tau_{pq}^2}{A\,\gamma_{a,p}},\qquad
  \frac{\partial\tau_{pq}}{\partial A}=\frac{\tau_{pq}}{A},
  \label{eq:dtau}
\end{equation}
which follow by writing $\tau_{pq}=A/R$ with $R=d_p/\gamma_{a,p}+d_q/\gamma_{a,q}$ and differentiating, e.g.\
$\partial\tau/\partial\gamma_{a,p}=-(A/R^2)\,\partial R/\partial\gamma_{a,p}=(A/R^2)\,d_p/\gamma_{a,p}^2$. An off-diagonal element
$H_{pq}=-\tau_{pq}/\sqrt{V_pV_q}$ depends on the volumes through $\partial H_{pq}/\partial V_p=-H_{pq}/(2V_p)$. In reverse mode these relations are used
backwards. A face coefficient $\tau_{pq}$ appears in three entries of $H$ (it adds $\tau_{pq}/V_p$ to $H_{pp}$, $\tau_{pq}/V_q$ to $H_{qq}$, and sets
$H_{pq}=H_{qp}$), so its adjoint collects these three contributions,
\[
  \adj\tau_{pq}=\frac{\adj H_{pp}}{V_p}+\frac{\adj H_{qq}}{V_q}-\frac{\adj H_{pq}+\adj H_{qp}}{\sqrt{V_pV_q}},
\]
and the adjoint of a mass follows as $\adj m_{a,p}=-(\gamma_{a,p}/m_{a,p})\sum_f\adj\tau_f\,\partial\tau_f/\partial\gamma_{a,p}$, summed over the faces
$f$ of cell $p$ normal to axis $a$. A cell width
affects the half-distances $d$, the areas $A$ of the transverse faces and the volumes $V$; a mass affects the coefficients $\tau$ of all faces of
its cell. The same relations hold for the lead block $(h_0,t)$, the contact coefficient $\tau_c$, the coupling $W$ and the shift $\delta$. This
assembly is local and costs $O(\Nx M)$; it is differentiated by reverse-mode AD \cite{paszke2019}, while the two expensive steps, the lead solve and
the RGF, are given hand-written adjoints (Secs.~\ref{sec:leadadj}, \ref{sec:rgfadj}).

\paragraph{Interface positions} If the interface between slices $i$ and $i+1$ is displaced by $dx_f$ at fixed total length, $\Delta x_i$ changes by
$+dx_f$ and $\Delta x_{i+1}$ by $-dx_f$, so that
\begin{equation}
  \frac{dT}{dx_f}=\frac{\partial T}{\partial\Delta x_i}-\frac{\partial T}{\partial\Delta x_{i+1}}.
  \label{eq:interface}
\end{equation}
In a layered design (Sec.~\ref{sec:rtd}), a layer of thickness $L$ resolved by $n$ equal cells has $\Delta x=L/n$ for those cells, and $dT/dL$ is the
sum of their width derivatives divided by $n$.

\subsection{Derivatives of the lead self-energies (O4)}
\label{sec:leadadj}

Following the implicit approach of Sec.~\ref{sec:tools}, we differentiate the surface equation rather than its solver. For the diagonal-hop lead,
$g=(E-h_0-TgT)^{-1}$ with $T=\diag(t)$. Differentiating $g^{-1}=E-h_0-TgT$ and multiplying by $g$ from both sides gives the linear relation
\[
  \mathcal L(dg)=R,\qquad \mathcal L(Z)=Z-gT\,Z\,Tg,\qquad R=g\,(dh_0+dT\,gT+Tg\,dT)\,g .
\]
The loss changes by $dL=\Re\tr(\adj g^Hdg)=\Re\tr(\adj g^H\mathcal L^{-1}(R))$. Moving $\mathcal L^{-1}$ to the other side of the inner product, as one
moves a matrix to the other side of a dot product by transposing it, gives $dL=\Re\tr(Y^HR)$, where $Y$ solves the adjoint equation
$\mathcal L^*(Y)=\adj g$ with $\mathcal L^*(Y)=Y-(gT)^HY(Tg)^H$. Since $T$ is real, this is the Stein equation
\begin{equation}
  Y-Tg^HY g^HT=\adj g,
  \label{eq:stein}
\end{equation}
and reading off the coefficients of $dh_0$ and $dT$ in $\Re\tr(Y^HR)$ gives the derivatives with respect to the lead layer,
\begin{equation}
  \adj h_0=\Re\big(g^HYg^H\big),\qquad
  \adj t_r=\Re\big[(gTg\,Y^Hg)_{rr}+(gY^H\,gTg)_{rr}\big].
  \label{eq:leadgrads}
\end{equation}
\begin{sproof}
We derive Eqs.~\eqref{eq:stein}--\eqref{eq:leadgrads}. Differentiating $g^{-1}=E-h_0-TgT$ gives $-g^{-1}dg\,g^{-1}=-dh_0-dT\,gT-T\,dg\,T-Tg\,dT$, so
$\mathcal L(dg)=R$ with $\mathcal L(Z)=Z-gTZTg$ and $R=g(dh_0+dT\,gT+Tg\,dT)g$. For $dL=\Re\tr(\adj g^H dg)$, set
$Y=(\mathcal L^*)^{-1}\adj g$, where $\mathcal L^*(Y)=Y-(gT)^HY(Tg)^H=Y-Tg^HYg^HT$ because $T$ is real. Then
$dL=\Re\tr(Y^HR)$. For the real symmetric $dh_0$,
$\Re\tr(Y^Hg\,dh_0\,g)=\Re\tr(gY^Hg\,dh_0)$, whose gradient is $\Re[(gY^Hg)^\top]$. Since $h_0$ and $T$ are real symmetric,
$g^\top=g$, so $(gY^Hg)^\top=g\bar Yg$, and $\Re(g\bar Yg)=\Re(\overline{g\bar Yg})=\Re(g^HYg^H)$. The $dT$ terms give
$\Re\tr(gTgY^Hg\,dT)+\Re\tr(gY^HgTg\,dT)$, i.e.\ the diagonal expression in Eq.~\eqref{eq:leadgrads}.
\end{sproof}
The same construction gives $\adj t=2t\,\Re\tr(Y^Hg^3)$ for the mode-space lead. Solving Eq.~\eqref{eq:stein} directly would require an
$M^2\times M^2$ linear system. The structure of the forward solution avoids this: in the basis that diagonalises $\gamma$, multiplication by
$g^HT$ from one side and by $Tg^H$ from the other becomes multiplication of the $(j,k)$ entry by the number $\overline{\gamma_j\gamma_k}$, so the
equation decouples entry by entry.

\begin{sthm}{Lemma}\label{lem:stein}\textup{(Diagonal Stein solve)}\enspace
With $\mathcal S$, $Q$, $\gamma_j$ as in Eq.~\eqref{eq:diaghop}, let
$\wh Y=Q^\top\mathcal S^{-1}Y\mathcal S^{-1}Q$ and $\wh G=Q^\top\mathcal S^{-1}\adj g\,\mathcal S^{-1}Q$.
Then Eq.~\eqref{eq:stein} is equivalent to
\begin{equation}
  \wh Y_{jk}=\frac{\wh G_{jk}}{1-\overline{\gamma_j\gamma_k}},
  \label{eq:steinsol}
\end{equation}
and the denominator vanishes only if $\gamma_j\gamma_k=1$. For the roots selected in Eq.~\eqref{eq:diaghop}, this happens only at a band edge
($\kappa_j=\kappa_k=\pm2$).
\end{sthm}
\begin{sproof}
From $g=\mathcal S^{-1}Q\diag(\gamma)Q^\top\mathcal S^{-1}$ and $T=\mathcal S^2$, we have
$Tg^H=\mathcal SQ\diag(\bar\gamma)Q^\top\mathcal S^{-1}$ and $g^HT=\mathcal S^{-1}Q\diag(\bar\gamma)Q^\top\mathcal S$.
Multiplying Eq.~\eqref{eq:stein} by $Q^\top\mathcal S^{-1}$ on the left and by $\mathcal S^{-1}Q$ on the right gives
$\wh Y-\diag(\bar\gamma)\wh Y\diag(\bar\gamma)=\wh G$, i.e.\ Eq.~\eqref{eq:steinsol}. For $|\kappa|>2$ the roots satisfy $|\gamma|<1$. For $|\kappa|<2$ they
satisfy $|\gamma|=1$, and since $\gamma_j\gamma_j'=1$ with $\gamma_j'=\bar\gamma_j$, the selected root is
$\gamma=\eu^{-\iu\phi}$ with $\phi\in(0,\pi)$. Hence $|\gamma_j\gamma_k|<1$ unless both are propagating, and then
$\gamma_j\gamma_k=\eu^{-\iu(\phi_j+\phi_k)}$ with $\phi_j+\phi_k\in(0,2\pi)$, which is never 1. Equality can occur only in the limit
$\phi\to0$ or $\pi$, i.e.\ $\kappa=\mp2$ (a band edge).
\end{sproof}
The solve costs $O(M^3)$ per energy, namely two changes of basis. Because
Eq.~\eqref{eq:steinsol} contains no differences of eigenvalues, it remains exact for degenerate modes, where direct differentiation of the
eigendecomposition would fail. In comparison with the implicit derivative of TB surface Green's functions in \cite{zhouyin2023}, the forward
solution here is exact rather than iterative, the adjoint equation is solved in closed form, and the lead may be heterogeneous across its
cross-section. Since $T(E)$ has square-root kinks where a lead channel opens, finite-difference checks have to avoid those energies
(Sec.~\ref{sec:verif}). The surface correction \eqref{eq:surfcorr} and $\Sigma=Wg_{\rm surf}W$ involve only small dense operations and are
differentiated by AD.

\subsection{Derivatives through the recursive Green's function (O3)}
\label{sec:rgfadj}

It remains to propagate $\adj T$ through Eq.~\eqref{eq:rgf} to the blocks $H_i$, the couplings $b_i$ and the self-energies $\Sigma_{L,R}$.
Automatic differentiation of the recursion does this but stores every intermediate block; we therefore derive two explicit adjoints.

\emph{Sensitivity form.} The potential sensitivity of Sec.~\ref{sec:tools} extends directly to every block of $H$. With $dG=G\,dH\,G$, a change
$dH_i$ of the block of slice $i$ changes the corner block by $dX=G_{0,i}\,dH_i\,G_{i,\Nx-1}$, and therefore
\[
  dT=2\Re\tr\big[C\,G_{0,i}\,dH_i\,G_{i,\Nx-1}\big]=2\Re\tr\big[(G_{i,\Nx-1}\,C\,G_{0,i})\,dH_i\big],
\]
with $C=\Gamma_RX^H\Gamma_L$,
where the cyclic property of the trace was used. The matrix multiplying $dH_i$ is the adjoint of $H_i$. The same argument applied to the couplings
$B_i$ and to the self-energies, which also enter through $\Gamma_{L,R}$, gives
\begin{equation}
\begin{aligned}
  \adj H_i&=2\Re\big[(G_{i,\Nx-1}\,C\,G_{0,i})^\top\big],\\
  \adj b_i&=2\Re\diag\big(G_{i+1,\Nx-1}CG_{0,i}+G_{i,\Nx-1}CG_{0,i+1}\big),\\
  \adj\Sigma_L&=2(XCG_{00})^H-2\iu\,X\Gamma_RX^H,\\
  \adj\Sigma_R&=2(G_{\Nx-1,\Nx-1}CX)^H-2\iu\,X^H\Gamma_LX.
\end{aligned}
\label{eq:sens}
\end{equation}
The diagonal of the first expression is the Gasparian--Christen--B\"uttiker formula \cite{gcb1996}. Only two families of blocks are required: the
first block row $G_{0,i}$, obtained from one sweep from the right, and the last block column $G_{i,\Nx-1}$, obtained from one sweep from the left.
No complex symmetry of $G$ is assumed.

\emph{Derivation of Eq.~\eqref{eq:sens}.} Let $A=z\Id-H-\Sigma$ be the block-tridiagonal system matrix, with $\Sigma_L$ in block $(0,0)$ and
$\Sigma_R$ in block $(\Nx{-}1,\Nx{-}1)$, and let $G=A^{-1}$, $X=G_{0,\Nx-1}$ and $T=\tr[\Gamma_LX\Gamma_RX^H]$. Since $\Gamma_{L,R}$ are Hermitian,
\begin{equation}
\begin{aligned}
&dT=\tr[d\Gamma_L\,D_L]+\tr[d\Gamma_R\,D_R]+2\Re\tr[C\,dX],\\
&D_L=X\Gamma_RX^H,\quad D_R=X^H\Gamma_LX,\quad C=\Gamma_RX^H\Gamma_L .
\end{aligned}
\label{eq:dT}
\end{equation}
From $dG=-G\,dA\,G=G(dH+d\Sigma)G$ and the block structure,
\begin{equation}
\begin{aligned}
dX={}&\sum_iG_{0,i}\,dH_i\,G_{i,\Nx-1}+\sum_i\big(G_{0,i}\,dB_i\,G_{i+1,\Nx-1}+G_{0,i+1}\,dB_i^H\,G_{i,\Nx-1}\big)\\
&+G_{00}\,d\Sigma_L\,X+X\,d\Sigma_R\,G_{\Nx-1,\Nx-1}.
\end{aligned}
\label{eq:dX}
\end{equation}
For a real block $H_i$, $2\Re\tr[C\,G_{0,i}\,dH_i\,G_{i,\Nx-1}]=2\Re\tr[(G_{i,\Nx-1}CG_{0,i})\,dH_i]$, whose gradient with respect to the
entries of $H_i$ is $2\Re[(G_{i,\Nx-1}CG_{0,i})^\top]$. With $dB_i=dB_i^H=\diag(db_i)$ real, the coupling terms give
$\adj b_{i,r}=2\Re[(G_{i+1,\Nx-1}CG_{0,i})_{rr}+(G_{i,\Nx-1}CG_{0,i+1})_{rr}]$. For a complex $\Sigma_L$ with $d\Gamma_L=\iu(d\Sigma_L-d\Sigma_L^H)$,
we have $\tr[d\Gamma_LD_L]=2\Re\tr[\iu D_L\,d\Sigma_L]$. Together with the $dX$ term this gives $dT=2\Re\tr[(XCG_{00}+\iu D_L)\,d\Sigma_L]$. In the
convention $dT=\Re\tr(\adj\Sigma_L^Hd\Sigma_L)$, this means $\adj\Sigma_L=2(XCG_{00})^H-2\iu D_L$, and likewise
$\adj\Sigma_R=2(G_{\Nx-1,\Nx-1}CX)^H-2\iu D_R$. These are the expressions in Eq.~\eqref{eq:sens}. The required blocks are the first block row
$G_{0,i}$, obtained from a right-connected sweep, and the last block column $G_{i,\Nx-1}$, obtained from a left-connected sweep.

\emph{Reverse sweep.} This is the exact adjoint of the recursion \eqref{eq:rgf}. It proceeds backwards over the slices and requires the states
$(g_i,P_i)$, where $P_i$ is the running prefix of the product for $X$. It generalises the potential-only adjoint of the prototype from which this
work started to all blocks, couplings and self-energies. Write the left-connected recursion as $\mathcal S_i=A_i-B_{i-1}^Hg_{i-1}B_{i-1}$, $g_i=\mathcal S_i^{-1}$, and
$P_{i+1}=P_ig_iB_i$ with $P_0=\Id$, so that $X=P_{\Nx-1}\mathcal S_{\Nx-1}^{-1}$. Its adjoint propagates $(\adj g_i,\adj P_i)$ backwards. It uses
$\adj{\mathcal S}=-g^H\adj g\,g^H$, $\adj A_i=\adj{\mathcal S}_i$ and $\adj g_{i-1}\mathrel{+}=-B_{i-1}\adj{\mathcal S}_iB_{i-1}^H$ (for diagonal real $B$), the
analogous product rules for $P$, and $\adj b_{i-1}$ from both uses of $B_{i-1}$. This needs the stored or recomputed $(g_i,P_i)$, which is where
checkpointing enters (Sec.~\ref{sec:ckpt}). Both routes agree with automatic differentiation to $10^{-12}$ (Table~\ref{tab:verif}).

\emph{Pattern representation.} All transverse blocks share one sparsity pattern, defined by the transverse faces. The assembly therefore represents
$H_i$ by its diagonal $d_i\in\R^M$ and $F\le2M$ off-diagonal values $o_i$, and the adjoint returns derivatives only for these values,
$\adj d_{i,r}=2\Re\,(L_iW_i)_{rr}$ and $\adj o_{i,f}=2\Re[(L_i)_{q,:}(W_i)_{:,p}+(L_i)_{p,:}(W_i)_{:,q}]$ for face $f=(p,q)$, with $W_i=CG_{0,i}$
and $L_i=G_{i,\Nx-1}$. These follow from the chain rule: if $H_i=\diag(d_i)+\sum_f o_{i,f}(e_pe_q^\top+e_qe_p^\top)$ over the shared pattern $f=(p,q)$, the chain rule applied to
$\adj H_i=2\Re[(L_iW_i)^\top]$, with $L_i=G_{i,\Nx-1}$ and $W_i=CG_{0,i}$, gives $\adj d_{i,r}=2\Re(L_iW_i)_{rr}$ and
$\adj o_{i,f}=2\Re[(L_iW_i)_{qp}+(L_iW_i)_{pq}]=2\Re[(L_i)_{q,:}(W_i)_{:,p}+(L_i)_{p,:}(W_i)_{:,q}]$. Each pattern entry costs one length-$M$
dot product, so $(L_iW_i)$ is never formed. An $\Nx\times M\times M$ array of derivatives is never formed.

\section{Computational implementation}
\label{sec:implementation}

\subsection{Structure of a gradient evaluation}

Algorithms~\ref{alg:forward}--\ref{alg:design} state the computation. Algorithm~\ref{alg:forward} evaluates the transmission and records
the quantities needed later, Algorithm~\ref{alg:backward} returns the exact gradient for given adjoints $\adj T_k$, and
Algorithm~\ref{alg:design} combines the two in the design loop of Sec.~\ref{sec:design}. In the software, the assembly
(Alg.~\ref{alg:forward}, lines 1--2) and its backward propagation (Alg.~\ref{alg:backward}, line 16) are PyTorch code differentiated by AD,
while the lead solve and the recursion are custom autograd functions whose backward passes implement the adjoints of
Secs.~\ref{sec:leadadj} and \ref{sec:rgfadj}. All computations use complex128 arithmetic.

\begin{algorithm}[htbp]
\caption{Forward pass: transmission of the 3D FV model}
\label{alg:forward}
\begin{algorithmic}[1]
\Require Parameters $p$ (Eq.~\eqref{eq:params}), energies $\{E_k\}_{k=1}^K$, storage mode $\in\{$none, all, every $k_c$th$\}$
\Ensure Transmissions $T(E_k)$ and the states required by Algorithm~\ref{alg:backward}
\State Assemble $\tau_{pq}$ by Eq.~\eqref{eq:tau}; $d_i,o_i,b_i$ of $H_i=\diag(d_i)+{}$pattern$(o_i)$ and $B_i=\diag(b_i)$ by Eq.~\eqref{eq:H}
\State Assemble each lead: $h_0$, $t$ by Eq.~\eqref{eq:leadlayer}; $\tau_c$, $W=\diag(w)$, $\delta=(\tau_c-\tau_{LL})/V_L$
\For{each energy $E_k$} \Comment{batched in practice}
  \For{each lead}
    \State $\mathcal S\gets\diag(\sqrt t)$;\; $Q\diag(\kappa)Q^\top\gets\mathcal S^{-1}(h_0-E_k)\mathcal S^{-1}$
    \State $\gamma_j\gets$ root of $\gamma_j^2+\kappa_j\gamma_j+1=0$ selected by Eq.~\eqref{eq:diaghop}
    \State $g_s\gets\mathcal S^{-1}Q\diag(\gamma)Q^\top\mathcal S^{-1}$;\; $g_{\rm surf}\gets(\Id-g_s\diag(\delta))^{-1}g_s$;\; $\Sigma\gets Wg_{\rm surf}W$
  \EndFor
  \State $\Gamma_{L,R}\gets\iu(\Sigma_{L,R}-\Sigma_{L,R}^H)$;\; $A_i\gets E_k\Id-H_i-\delta_{i0}\Sigma_L-\delta_{i,\Nx-1}\Sigma_R$
  \State $\mathcal S_0\gets A_0$;\; $g_0\gets\mathcal S_0^{-1}$;\; $P_0\gets\Id$
  \For{$i=1,\dots,\Nx-1$}
    \State $P_i\gets P_{i-1}\,g_{i-1}B_{i-1}$;\; $\mathcal S_i\gets A_i-B_{i-1}^Hg_{i-1}B_{i-1}$;\; $g_i\gets\mathcal S_i^{-1}$ \Comment{Eq.~\eqref{eq:rgf}}
    \State Keep $(g_{i-1},P_{i-1})$ if the storage mode requires it
  \EndFor
  \State $X\gets P_{\Nx-1}\,\mathcal S_{\Nx-1}^{-1}$;\; $T(E_k)\gets\tr[\Gamma_LX\Gamma_RX^H]$ \Comment{Eq.~\eqref{eq:T}}
\EndFor
\State \Return $\{T(E_k)\}$, the lead data $(Q,\gamma,g_s)$ and the stored states
\end{algorithmic}
\end{algorithm}

\begin{algorithm}[htbp]
\caption{Backward pass: exact gradient of $L(T(E_1),\dots,T(E_K))$ (sensitivity route)}
\label{alg:backward}
\begin{algorithmic}[1]
\Require Output of Algorithm~\ref{alg:forward}; adjoints $\adj T_k=\partial L/\partial T(E_k)$
\Ensure $\nabla_pL$ for all parameters in Eq.~\eqref{eq:params}
\For{each energy $E_k$}
  \State $G_{0,i}\gets$ first block row (sweep from the right);\; $G_{i,\Nx-1}\gets$ last block column (sweep from the left)
  \State $C\gets\adj T_k\,\Gamma_RX^H\Gamma_L$
  \For{$i=0,\dots,\Nx-1$} \Comment{Eq.~\eqref{eq:sens}, pattern form}
    \State $W_i\gets CG_{0,i}$;\; $L_i\gets G_{i,\Nx-1}$
    \State $\adj d_{i,r}\mathrel{+}=2\Re(L_iW_i)_{rr}$;\; $\adj o_{i,f}\mathrel{+}=2\Re[(L_i)_{q,:}(W_i)_{:,p}+(L_i)_{p,:}(W_i)_{:,q}]$ for $f=(p,q)$
    \State $\adj b_i\mathrel{+}=2\Re\diag\big(G_{i+1,\Nx-1}CG_{0,i}+G_{i,\Nx-1}CG_{0,i+1}\big)$ \Comment{$i<\Nx-1$}
  \EndFor
  \State $\adj\Sigma_L\gets2(XCG_{00})^H-2\iu\,\adj T_k\,X\Gamma_RX^H$;\; $\adj\Sigma_R\gets2(G_{\Nx-1,\Nx-1}CX)^H-2\iu\,\adj T_k\,X^H\Gamma_LX$
  \For{each lead}
    \State $(\adj W,\adj\delta,\adj g_s)\gets$ adjoint of $\Sigma=W(\Id-g_s\diag(\delta))^{-1}g_sW$ \Comment{AD, small dense}
    \State $\wh G\gets Q^\top\mathcal S^{-1}\adj g_s\mathcal S^{-1}Q$;\; $\wh Y_{jk}\gets\wh G_{jk}/(1-\overline{\gamma_j\gamma_k})$;\; $Y\gets\mathcal SQ\wh YQ^\top\mathcal S$ \Comment{Lemma~\ref{lem:stein}}
    \State $\adj h_0\mathrel{+}=\Re(g_s^HYg_s^H)$;\; $\adj t_r\mathrel{+}=\Re[(g_sTg_sY^Hg_s)_{rr}+(g_sY^Hg_sTg_s)_{rr}]$ \Comment{Eq.~\eqref{eq:leadgrads}}
  \EndFor
\EndFor
\State Propagate $(\adj d,\adj o,\adj b,\adj h_0,\adj t,\adj W,\adj\delta)$ through the assembly (Eqs.~\eqref{eq:dtau}, \eqref{eq:H}, \eqref{eq:leadlayer}) by AD
\State \Return $\nabla_pL$
\Statex \emph{Reverse-sweep variant:} replace lines 2--8 by the adjoint of Eq.~\eqref{eq:rgf} over the stored or recomputed states
$(g_i,P_i)$ (Secs.~\ref{sec:rgfadj}, \ref{sec:ckpt}).
\end{algorithmic}
\end{algorithm}

\begin{algorithm}[htbp]
\caption{Gradient-based design with the forward and backward passes}
\label{alg:design}
\begin{algorithmic}[1]
\Require Design variables $\theta^{(0)}$, map $\theta\mapsto p(\theta)$ (e.g.\ density or composition to $(m,U)$, thicknesses to $\Delta x$),
target $T^\star$, energies $\{E_k\}$, optimiser (Adam), iterations $N_{\rm it}$, optional schedule (e.g.\ $\beta$ continuation)
\Ensure Design $\theta^\star$ and its independently re-evaluated objective
\For{$n=0,\dots,N_{\rm it}-1$}
  \State $p\gets p(\theta^{(n)})$ \Comment{taped by AD}
  \State $\{T(E_k)\}\gets$ Algorithm~\ref{alg:forward}$(p)$
  \State $J\gets\frac1K\sum_k(T(E_k)-T^\star(E_k))^2$;\; $\adj T_k\gets\frac2K(T(E_k)-T^\star(E_k))$ \Comment{Eq.~\eqref{eq:intro_inverse}}
  \State $\nabla_pJ\gets$ Algorithm~\ref{alg:backward}$(\{\adj T_k\})$;\; $\nabla_\theta J\gets(\partial p/\partial\theta)^\top\nabla_pJ$ \Comment{AD}
  \State $\theta^{(n+1)}\gets$ optimiser step with $\nabla_\theta J$; update the schedule
\EndFor
\State Round or post-process $\theta^\star$ if required; re-evaluate $J(\theta^\star)$ with the dense oracle
\State \Return $\theta^\star$, $J(\theta^\star)$
\end{algorithmic}
\end{algorithm}

\paragraph{Verification oracle} An independent NumPy implementation assembles the same model, forms the full matrix $E\Id-H-\Sigma$ and inverts
it densely. It shares no recursion or adjoint code with the PyTorch implementation and is used, for small systems only, to check $T$, to compute
finite differences and to re-evaluate every final design in Sec.~\ref{sec:design}. The code is covered by 150 automated tests.

\subsection{Memory of the gradient routes and checkpointing}
\label{sec:ckpt}

The three routes to the same gradient differ in what they retain for the backward pass. Autograd keeps every intermediate block, the reverse
sweep keeps the two blocks $(g_i,P_i)$ per slice, and the sensitivity form keeps the first block row and the last block column, about two blocks
per slice in the pattern representation. In all three cases the memory grows as $\Nx M^2$. Segment checkpointing \cite{griewank2000} removes this
growth for the reverse sweep: the forward pass retains only every $k$th state, and when the backward pass reaches a state that was not retained,
the segment is recomputed once from the preceding checkpoint and its states are released as soon as they are consumed.

\begin{sthm}{Proposition}\label{prop:ckpt}\textup{(Exact counts)}\enspace
For $\Nx\ge2$ and $1\le k\le\Nx-1$, the checkpointed reverse adjoint returns gradients identical in exact arithmetic to those of the
uncheckpointed one. It holds at most $\ceil{(\Nx-1)/k}+(k-1)$ states (two $M\times M$ blocks each) and performs $\Nx+(\Nx-1)-\ceil{(\Nx-1)/k}$ LU
solves in the backward pass. The number of states is smallest near $k=\sqrt{\Nx-1}$, where it is $O(\sqrt{\Nx})$.
\end{sthm}
For example, with $\Nx=10$ and $k=3$ the forward pass keeps the states of slices 0, 3 and 6 ($\ceil{9/3}=3$ states) instead of 9. When the backward
pass needs slice 8, it recomputes slices 7 and 8 from the checkpoint at slice 6, uses them and discards them, and proceeds in the same way through the
other segments. At most $3+2=5$ states are alive at any time, at the price of $10+9-3=16$ instead of 10 backward solves.
\begin{sproof}
Exactness holds because the recomputed states are produced by the same deterministic operations from the same stored inputs.
The forward sweep keeps the states $i\in\{0,k,2k,\dots\}\cap[0,\Nx-2]$, which number $\ceil{(\Nx-1)/k}$. During the backward
pass, at most one segment of at most $k-1$ recomputed states is live at a time, in addition to the checkpoints not yet
consumed, which gives the bound. The backward pass performs one LU solve per slice for $\mathcal S_{\Nx-1}$ and the reverse sweep
($\Nx$ solves), plus one solve per recomputed state. Every state that is not a checkpoint is recomputed exactly once, and there are
$(\Nx-1)-\ceil{(\Nx-1)/k}$ of them. The function $\ceil{n/k}+k-1$ is minimised near $k=\sqrt n$.
\end{sproof}
The counts are checked exactly for 30 pairs $(\Nx,k)$ in the test suite. Only one-level
checkpointing is implemented, not the binomial schedules of \cite{griewank2000}.

\paragraph{An unstable alternative} Storage could be avoided entirely by inverting the recursion during the backward pass,
$g_{i-1}=B^{-H}(A_i-g_i^{-1})B^{-1}$. For a barrier device with $3\times3$ cells per slice, the reconstructed $g_0$ has a relative error of
$2\times10^{-8}$ at $\Nx=10$ but $O(1)$ at $\Nx=30$ and 60, for both propagating and decaying energies. The backward recursion is exponentially
unstable, which is why states are stored and recomputed instead.

\subsection{Cost model and scalability}
\label{sec:costmodel}

Per energy, the forward pass costs $\Nx$ dense LU factorisations, i.e.\ $O(\Nx M^3)$ time, and $O(M^2)$ memory. A gradient costs a small multiple
of this time, together with about $2\Nx M^2$ complex numbers of storage for the pattern routes, or about $2\sqrt{\Nx}M^2$ with checkpointing; the
lead solve adds one $M\times M$ eigendecomposition per energy. The $M^3$ term dominates. Extrapolating our measurements as $M^3$ (an estimate, not a
measurement), a $10\times10$\,nm cross-section at 0.2\,nm resolution ($M=2500$) would require about 3\,min per energy for 16 slices and 95\,MiB per
block. Checkpointing makes the memory of such a calculation affordable, but not its run time. Device-scale cross-sections therefore require
structured slice solvers, for instance nested dissection within a slice, or GPU batching; neither is implemented here.

\section{Results}
\label{sec:results}

All timings and memory figures were obtained in complex128 arithmetic and are indicative only. The results are presented in the order forward verification, derivative verification,
cost, reconstruction of published examples and design.

\subsection{Verification of the forward model and the derivatives}
\label{sec:verif}

\begin{figure}[htbp]
\centering
\includegraphics[width=\textwidth]{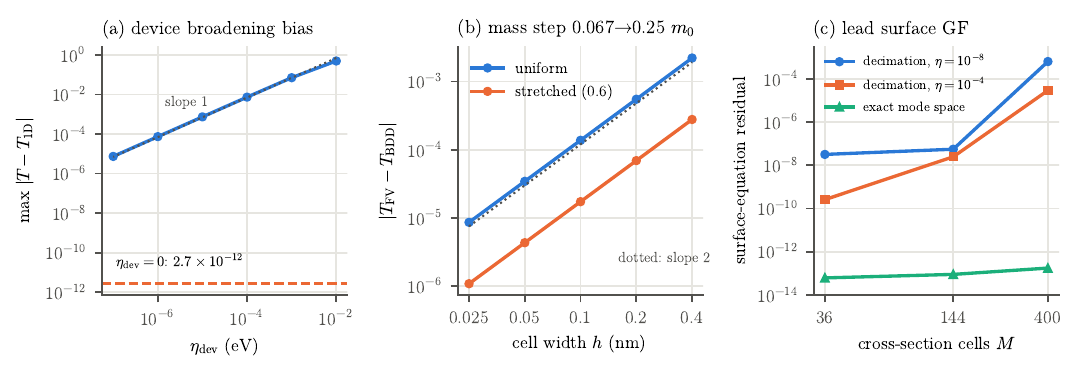}
\caption{Forward verification. (a)~Maximum transmission error against the exact 1D solver of the upstream
code on its double-barrier device (60 energies) as a function of the device broadening $\etad$. The error is linear in
$\etad$; with $\etad=0$ it is $2.7\times10^{-12}$. (b)~Transmission across a mass step
$0.067\to0.25\,m_0$ against the exact BenDaniel--Duke result, on uniform meshes and on meshes whose cells on the right
are stretched by $0.6$. The observed order is $2.00$ in both cases. (c)~Surface-equation residual of the
lead Green's function: decimation \cite{lopezsancho1985} degrades with cross-section size ($6.2\times10^{-4}$ at
$M=400$, $\etal=10^{-8}$), while the exact mode-space solver stays at $10^{-13}$.}
\label{fig:verif}
\end{figure}

Every check in this subsection is an automated test or a scripted experiment with archived raw data (Sec.~\ref{sec:code}); they are
summarised in Fig.~\ref{fig:verif} and Table~\ref{tab:verif}. The forward model is compared with the prototype from which this work started,
the 1D solver, closed-form results (mass steps, separable devices and channel counting), an explicitly truncated lead and the independent
dense oracle. The derivatives are checked at two levels: the hand-written adjoints against autograd, and both against central finite
differences computed with the dense oracle, for every parameter class.

\begin{table}[htbp]
\centering\normalsize
\caption{Forward and gradient verification (max over the cases listed; ``rel'' = relative).}
\label{tab:verif}
\begin{adjustbox}{max width=\textwidth}\begin{tabular}{@{}p{0.55\textwidth}p{0.38\textwidth}@{}}
\toprule
Check & Result \\
\midrule
New FV code vs.\ 3D prototype (5 shapes/BCs, anisotropic mass) & blocks ${\le}10^{-13}$, $\Sigma,A,T\le10^{-11}$ \\
Plane-current conservation, 5 random heterogeneous devices $\times$ 3 energies & rel.\ deviation $5.4\times10^{-15}$ \\
Transverse eigenvalues, Dirichlet/Neumann, uniform/stretched & observed order 1.97--2.09 $\to$ 2.000 \\
3D separable device vs.\ sum of 1D modes (mismatched leads, non-uniform mesh) & ${\le}10^{-8}$ \\
Surface correction vs.\ 1500-layer explicit lead & $10^{-10}$ \\
RGF vs.\ dense: random complex block-tridiagonal ($\Nx\le7$), all diagonal blocks & ${\le}10^{-12}$ \\
RGF vs.\ dense: FV devices, mismatched leads, 3 BC sets, $\etad\in\{0,10^{-3}\}$ & ${\le}10^{-11}$ \\
Matched wire: $T$ = number of open channels (up to ${\ge}5$) & ${\le}10^{-6}$ \\
Diagonal-hop lead: surface residual; matched core--clad wire & ${\le}1.5\times10^{-14}$; integer $T$ \\
\midrule
Torch assembly vs.\ NumPy assembly (4 shape/BC sets) & ${\le}10^{-13}$ \\
Reverse and sensitivity adjoints vs.\ autograd, all 17 parameter tensors & ${\le}10^{-12}\times$ scale \\
Directional central FD (Richardson) through the dense NumPy path, every parameter class & rel.\ ${\le}10^{-6}$ (typ.\ $4\times10^{-12}$--$10^{-10}$) \\
Mode-space $g_s$ adjoint, degenerate square cross-section & rel.\ ${\le}10^{-6}$ vs.\ FD \\
Diagonal-hop $g$ adjoint; core--clad device incl.\ lead $m_x(y,z)$ & FD rel.\ ${\le}10^{-5}$; vs.\ autograd ${\le}10^{-11}$ \\
Interface-position derivative vs.\ moving-interface FD & rel.\ ${\le}10^{-6}$ \\
$dT/dm_2$ for a 1D mass step vs.\ continuum BenDaniel--Duke derivative & observed second order \\
Checkpointed vs.\ uncheckpointed adjoint, 30 $(\Nx,k)$ pairs & $T$ bitwise; gradients ${\le}10^{-14}$ \\
\bottomrule
\end{tabular}\end{adjustbox}
\end{table}

Two of the forward results affect how the solver should be used. The transmission error grows linearly with the device broadening
(Fig.~\ref{fig:verif}a), and the value $\eta=10^{-3}$\,eV used in the prototype produces an error of $7.1\times10^{-2}$ at a resonance, so a
finite $\etad$ cannot be treated as a harmless regulariser in resonant devices. Decimation, in turn, loses accuracy as the cross-section grows
(Fig.~\ref{fig:verif}c), which is the reason for the exact lead solvers of Sec.~\ref{sec:leads}. For the derivative checks, the square-root
kink of $T(E)$ at channel openings is the main source of spurious disagreement. Two early apparent adjoint failures were finite-difference
errors near such a threshold, and the finite differences converged to the adjoint as the step was reduced; the tests therefore use energies
away from thresholds.

\subsection{Computational cost}
\label{sec:cost}

Memory is reported as the peak increase of the resident set, sampled every 0.5\,ms in a fresh process and measured from a baseline after
warm-up and \code{malloc\_trim}, with the glibc mmap threshold fixed at 128\,KiB. Without the fixed threshold the allocator retained freed
blocks, and identical runs differed by up to 25\%.

\paragraph{Forward pass} At $M=36$ and 8 energies, the RGF time grows from 2.7 to 46\,ms as $\Nx$ increases from 8 to 128 (log--log slope
1.17), whereas dense inversion already takes 4.95\,s at $\Nx=64$ (slope 2.75); the two methods agree to $6.7\times10^{-15}$. At $\Nx=16$ the time
grows from 1.3 to 679\,ms as $M$ increases from 16 to 400, with slope 2.6, approaching the $M^3$ behaviour of Sec.~\ref{sec:costmodel}. The
forward memory is independent of $\Nx$ (about 14\,MiB at $M=256$). The mode-space lead takes 0.05\,s per call at $M=400$, compared with 2.6\,s
for decimation.

\begin{table}[htbp]
\centering\normalsize
\caption{Peak memory increase (MiB) of a full gradient including assembly, $M=256$, one energy. One complex128
$M\times M$ block is 1\,MiB. The last row is the incremental cost per slice between $\Nx=64$ and 128, in blocks.}
\label{tab:mem}
\begin{adjustbox}{max width=\textwidth}\begin{tabular}{@{}rrrrrr@{}}
\toprule
$\Nx$ & autograd & reverse (dense blocks) & sensitivity (dense blocks) & reverse (pattern) & sensitivity (pattern)\\
\midrule
16  & 123 & 79  & 73  & 63  & 63 \\
32  & 229 & 128 & 122 & 96  & 97 \\
64  & 455 & 227 & 221 & 164 & 164 \\
128 & 911 & 423 & 418 & 296 & 297 \\
\midrule
blocks/slice & 7.12 & 3.06 & 3.06 & 2.07 & 2.07 \\
\bottomrule
\end{tabular}\end{adjustbox}
\end{table}

\paragraph{Gradient memory} Without checkpointing (Table~\ref{tab:mem}), the pattern-form adjoints use $3.1\times$ less memory than autograd at
$\Nx=128$, and the memory per slice falls from about 7.1 to about 2.1 blocks, close to the two-block minimum identified in Sec.~\ref{sec:ckpt}. A
model of two blocks per slice plus about 40\,MiB of fixed overhead reproduces the measured 296\,MiB at $\Nx=128$, so the storage is accounted
for by the algorithm rather than by implementation overhead.

\begin{figure}[htbp]
\centering
\includegraphics[width=\textwidth]{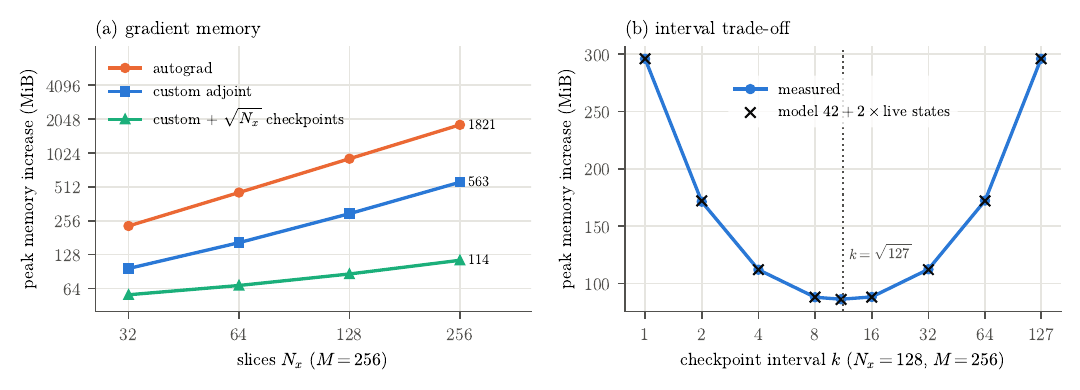}
\caption{Gradient memory with checkpointing ($M=256$, one energy, full gradient including assembly). (a)~Peak
memory against $\Nx$. Autograd and the uncheckpointed custom adjoint grow linearly, while the $\sqrt{\Nx}$-checkpointed adjoint
grows as ${\sim}\sqrt{\Nx}$ above a constant of about 42\,MiB. (b)~Interval trade-off at $\Nx=128$. The measured peak (line)
matches $42+2\times$(live states) MiB (crosses) to within about 1\,MiB, with its minimum at $k=11\approx\sqrt{127}$.}
\label{fig:mem}
\end{figure}

\begin{table}[htbp]
\centering\normalsize
\caption{Checkpointing, $M=256$, one energy: peak memory increase (MiB) / median forward+backward time (s) over 3 runs.
Backward LU solves are given for the reverse routes.}
\label{tab:ckpt}
\begin{adjustbox}{max width=\textwidth}\begin{tabular}{@{}rcccc@{}}
\toprule
$\Nx$ & autograd & reverse & reverse + $\sqrt{\Nx}$ checkpoints & sensitivity \\
\midrule
32  & 230 / 0.56  & 96 / 0.55 (32 solves)   & 56 / 0.57 (57 solves)   & 97 / 0.48 \\
64  & 456 / 0.98  & 163 / 0.82 (64)  & 68 / 1.11 (119) & 164 / 0.98 \\
128 & 910 / 4.54  & 296 / 2.12 (128) & 86 / 2.35 (243) & 297 / 1.97 \\
256 & 1821 / 15.19 & 563 / 3.76 (256) & 114 / 4.46 (495) & 563 / 3.64 \\
\bottomrule
\end{tabular}\end{adjustbox}
\end{table}

\paragraph{Checkpointing} At $\Nx=256$ (Table~\ref{tab:ckpt}, Fig.~\ref{fig:mem}), checkpointing every $\sqrt{\Nx}$ slices reduces the memory by
$16\times$ relative to autograd and by $4.9\times$ relative to the uncheckpointed adjoint. The price is 19\% more time than the uncheckpointed
reverse sweep (495 instead of 256 backward solves), and the checkpointed adjoint remains $3.4\times$ faster than autograd. Above the fixed
overhead, the checkpointed memory is 14, 26, 44 and 72\,MiB for $\Nx=32$, 64, 128 and 256, which follows the $\sqrt{\Nx}$ growth predicted by
Proposition~\ref{prop:ckpt}. Time differences below about 20\% are within run-to-run variation.

\subsection{Reconstruction and consistency study of published 3D FV-NEGF examples}
\label{sec:mosallanejad}

Mosallanejad, Chiu and Dou \cite{mosallanejad2025} introduced a space-averaged FV formulation of 3D NEGF and illustrated it with two examples:
Ex.~1, a Si/\SiO\ core--clad wire, and Ex.~2, a Si quantum dot coupled to two such wires through oxide barriers. These examples test the forward
model on a published 3D problem with material interfaces. The paper specifies the materials (Si masses $(0.2,0.2,0.9)$, \SiO\ mass 0.5, band
offset 3.1\,eV, hard outer walls) and the geometry, but not the broadening, the mesh distribution or numerical tables, and the code is not
public. Reference values were therefore read from the figure annotations of the arXiv version, and five assumptions were made:
(A1)~a $6\times6$\,nm cross-section, since 900 cells $=30\times30$;
(A2)~both a uniform 0.2\,nm mesh and an interface-graded 900-cell mesh, since the distribution is not given;
(A3)~leads identical to the core--clad wire;
(A4)~0.25\,nm $x$-cells in the Ex.~2 wires;
(A5)~an ``isolated dot'' consisting of a $2\times2\times2$\,nm Si cube in a $6\times6\times6$\,nm \SiO\ box.
The study is therefore a \emph{reconstruction and consistency study under documented assumptions}, not an exact replication. We use $\etad=0$,
the exact diagonal-hop leads (required because the $x$-mass differs between Si and \SiO) and an exact decomposition into mirror-symmetry sectors
(off-sector coupling ${\le}3.4\times10^{-15}$). Energy levels are referenced to an independent conforming finite-element (FE) eigensolver with
trilinear ($Q_1$) elements, which shares no code with the FV implementation and converges at second order.

\begin{figure}[htbp]
\centering
\includegraphics[width=0.85\textwidth]{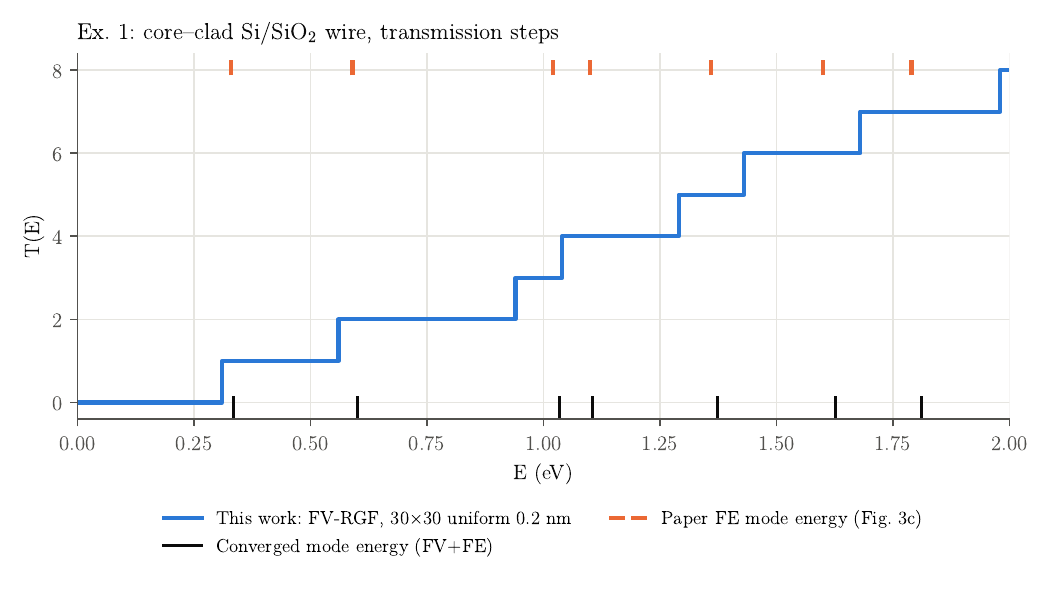}\\[8pt]
\includegraphics[width=0.85\textwidth]{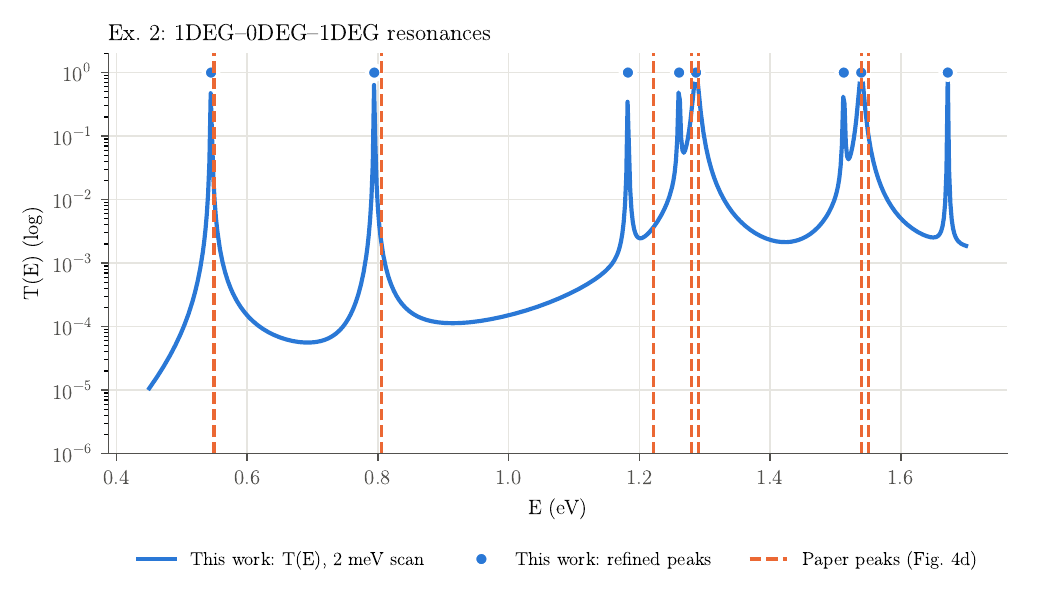}
\caption{Reconstruction of the examples of \cite{mosallanejad2025} under assumptions A1--A5. Top: Ex.~1 transmission of the matched core--clad wire on
a uniform $30\times30$ (0.2\,nm) cross-section, with exact integer plateaus. Ticks mark our converged mode energies (black)
and the paper's FE energies (orange). Bottom: Ex.~2 transmission on mesh A (uniform $30\times30$, 0.125\,nm $x$-cells),
with the refined unit-height peaks and the paper's peak positions (dashed).}
\label{fig:mos}
\end{figure}

\begin{table}[htbp]
\centering\normalsize
\caption{Ex.~1 cross-section modes and Ex.~2 dot states (eV). ``Converged'' denotes FV and FE after Richardson extrapolation; the
FV--FE gap is below 0.1\,meV for Ex.~1 and $\pm$3--5\,meV for Ex.~2.}
\label{tab:mos1}
\begin{adjustbox}{max width=\textwidth}\begin{tabular}{@{}lccccccc@{}}
\toprule
Ex.~1 mode & $E_1$ & $E_2$ & $E_3$ & $E_4$ & $E_5$ & $E_6$ & $E_7$ \\
\midrule
Converged (this work) & 0.335 & 0.600 & 1.035 & 1.105 & 1.374 & 1.626 & 1.811 \\
Paper FE \cite{mosallanejad2025} & 0.33 & 0.59 & 1.02 & 1.10 & 1.36 & 1.60 & 1.79 \\
FV, uniform 900 cells & 0.311 & 0.559 & 0.945 & 1.040 & 1.290 & 1.432 & 1.677 \\
FV, graded 900 cells & 0.326 & 0.585 & 1.006 & 1.078 & 1.341 & 1.567 & 1.763 \\
\midrule
Ex.~2 dot state & $E_1$ & $E_2$ & $E_3$ & $E_{4}{=}E_5$ & $E_{6}{=}E_7$ & & \\
\midrule
Converged (this work) & 0.576 & 0.843 & 1.279 & 1.329 & 1.599 & & \\
Paper FE \cite{mosallanejad2025} & 0.57 & 0.84 & 1.28 & 1.33 & 1.60 & & \\
\bottomrule
\end{tabular}\end{adjustbox}
\end{table}

\paragraph{Ex.~1} The FE mode energies reported in the paper lie 5--26\,meV (0.5--1.6\%) \emph{below} our converged values
(Table~\ref{tab:mos1}). A conforming FE method converges to the eigenvalues from above and our FV scheme from below, and both approach the same
limit, so the published values appear slightly low; the reason cannot be determined from the text. The FV-RGF transmission shows exact integer
steps (Fig.~\ref{fig:mos}, top), each within 5\,meV (half the scan spacing) of the FV mode energy on the same mesh, which reproduces the
verification argument of the original paper. On 900-cell meshes the FV mode energies themselves lie 9--199\,meV below the converged values,
depending on the cell distribution.

\paragraph{Ex.~2} The isolated-dot energies agree with the paper to within 6\,meV and both degenerate pairs are reproduced
(Table~\ref{tab:mos1}), which supports assumption A5 and the material parameters. Transport yields seven resonances of unit height
(Fig.~\ref{fig:mos}, bottom; Table~\ref{tab:mos2}). Coupling to the wires splits the degenerate pairs, and the states excited along $x$, which
couple most strongly to the wires, give broader peaks (half-width about 4\,meV, compared with 0.3--0.8\,meV).

\begin{table}[htbp]
\centering\normalsize
\caption{Ex.~2 resonance peaks (eV). Mesh A: uniform $30\times30$, 0.125\,nm $x$-cells between the barriers. B: uniform
$45\times45$. C: $30\times30$ with 0.0625\,nm $x$-cells. D: graded 900 cells. ``Extrap.'' is the second-order extrapolation
with additive cross-section and $x$ corrections, with its uncertainty in meV. The paper's peaks are matched in sorted order.}
\label{tab:mos2}
\begin{adjustbox}{max width=\textwidth}\begin{tabular}{@{}lccccccc@{}}
\toprule
State & A & B & C & D & Extrap.\ ($\pm$meV) & Dot ref. & Paper \\
\midrule
$E_1$ (1,1,1)     & 0.5445 & 0.5567 & 0.5509 & 0.5586 & 0.575 (12) & 0.576 & 0.549 \\
$E_2$ (1,1,2)     & 0.7943 & 0.8156 & 0.8010 & 0.8201 & 0.842 (19) & 0.843 & 0.806 \\
$E_3$ (1,1,3)     & 1.1825 & 1.2300 & 1.1896 & 1.2423 & 1.278 (40) & 1.279 & 1.221 \\
$E_{4/5}$, $y$-excited & 1.2609 & 1.2938 & 1.2663 & 1.2966 & 1.327 (28) & 1.329 & 1.280 \\
$E_{4/5}$, $x$-excited & 1.2868 & 1.2974 & 1.3048 & 1.2981 & 1.330 (14) & 1.329 & 1.290 \\
$E_{6/7}$, $y$-excited & 1.5129 & 1.5556 & 1.5186 & 1.5610 & 1.597 (36) & 1.599 & 1.540 \\
$E_{6/7}$, $x$-excited & 1.5396 & 1.5591 & 1.5586 & 1.5618 & 1.600 (22) & 1.599 & 1.551 \\
\bottomrule
\end{tabular}\end{adjustbox}
\end{table}

\paragraph{Interpretation} With 900-cell cross-sections the resonance positions depend on the cell distribution by up to 60\,meV (mesh A
versus D), and the published peaks lie between meshes A and D for all seven states. Our mesh-extrapolated peaks lie within 2.1\,meV of the
isolated-dot states. The extrapolation uncertainty (12--40\,meV, heuristic, from two cross-section levels) is, however, larger than several of
the 20--60\,meV differences between peaks and bound states that the paper interprets as resonance shifts. We therefore conclude only that
\emph{the resonance positions in this example are strongly mesh sensitive, and the available numerical evidence does not permit an unambiguous
separation of discretisation effects from physical resonance shifts}. Resolving this question would require a converged 3D transport calculation
on finer cross-sections, which was not carried out here, together with
the original mesh.

\subsection{Design studies}
\label{sec:design}

The two design studies use the derivatives in two different parametrisations. In Study A (Sec.~\ref{sec:modefilter}) a material density in each
cell determines the mass and the band offset together; in Study B (Sec.~\ref{sec:rtd}) the variables are continuous interface positions and alloy
compositions. Both studies are numerical demonstrations of the differentiation framework in specific settings, and both include ablations in which
one class of derivatives is removed while the forward model is left unchanged:
\begin{itemize}[leftmargin=*,itemsep=1pt,topsep=2pt]
\item \emph{mass dropped}: the mass fields are detached from the gradient computation, so the gradient flows only through $U$ (and the geometry);
\item \emph{geometry frozen}: the cell widths are not design variables, which corresponds to what can be optimised without geometry derivatives;
\item \emph{potential only}: both restrictions together, which corresponds to the classical potential sensitivity \cite{gcb1996}.
\end{itemize}
Every reported objective value is obtained by re-evaluating the final design with the independent dense oracle. All arms of a study share their
random seeds, and arms are therefore compared in pairs: we report the median over seeds of the paired ratio of objectives with a bootstrap 95\%
confidence interval, two-sided Wilcoxon signed-rank and exact sign tests, and Holm's correction where several comparisons are made. The protocols
were written before the runs and specified an unpaired Mann--Whitney test; we adopted the paired tests after review, because the seeds are shared,
and report the Mann--Whitney values for transparency.

\subsubsection{Study A: voxel single-mode filter in a Si/\SiO\ wire}
\label{sec:modefilter}

\paragraph{Problem} A Si/\SiO\ core--clad wire with a $3\times3$\,nm cross-section ($10\times10$ cells of 0.3\,nm), a $1.8\times1.8$\,nm Si core,
hard outer walls and the materials of Sec.~\ref{sec:mosallanejad} has lead channels opening at 0.337, 0.609, 0.991 and 1.144\,eV, and therefore
carries two channels between 0.609 and 0.991\,eV. The task is to choose the Si/\SiO\ layout of a $3.6\times3\times3$\,nm central section
($12\times10\times10=1200$ cells, in a device of 20 slices) such that \emph{exactly one} channel is transmitted throughout the window
$W=[0.666,0.838]$\,eV:
\begin{equation}
  J=\frac1{12}\sum_{k=1}^{12}\big(T(E_k)-1\big)^2,\qquad E_k\ \text{uniform in } W.
\end{equation}
The plain wire has $T\equiv2$ and $J=1$. The layout is not constrained to be separable or uniform along $x$.

\paragraph{Parametrisation} Each design cell carries a density $\rho\in[0,1]$, with $1$ denoting Si. Following standard topology optimisation
\cite{bendsoe2003,wang2011}, $\rho$ is obtained from free variables $\theta$ by a sigmoid, a $3\times3\times3$ smoothing filter with weights
$[1,2,1]^{\otimes3}$ and the projection
$\rho=\frac{\tanh(\beta/2)+\tanh(\beta(\tilde\rho-1/2))}{2\tanh(\beta/2)}$, which drives $\rho$ towards 0 or 1 as the sharpness $\beta$ is increased
during the optimisation. Materials are interpolated per cell, linearly in the inverse mass and in the offset:
$\gamma_a=\rho\,\gamma_a^{\rm Si}+(1-\rho)\gamma_a^{\rm SiO_2}$ and $U=(1-\rho)\times3.1$\,eV, so that the design changes mass and potential
together. The leads use the exact diagonal-hop solver, because the $x$-mass varies across the wire. Optimisation uses Adam \cite{kingma2015}
(learning rate 0.15, 60 iterations per value of $\beta$) with the sensitivity adjoint. The design gradient agrees with finite differences computed
with the dense oracle to $2.0\times10^{-9}$ relative, and the mass-dropped gradient differs from it by 8.0\% in norm.

\paragraph{Protocols} The baselines are the plain wire and the best of 45 hand-chosen centred rectangular constrictions (length 4--12 slices, Si
core $w_y\times w_z\in\{2,4,6\}^2$ cells), namely 10 slices with a $6\times4$ core and $J=2.2\times10^{-4}$. This family was chosen in the knowledge
that the second channel is excited along $z$, which favours the baseline. Random search evaluates 300 random designs at $\beta=16$. The exploratory
runs (E5) use schedule v1 ($\beta=1,2,4,8,16$) and schedule v2 ($\beta$ up to 64 with a penalty on intermediate densities), with 5 seeds per arm;
v2 was introduced \emph{after} the v1 results had been seen. The confirmatory runs (E5c) use v2 unchanged with 20 previously unused seeds per arm,
under a protocol written before the runs.

\begin{table}[htbp]
\centering\normalsize
\caption{Study A results. All $J$ values are for binarised designs ($\rho>0.5$) re-evaluated by the dense oracle. ``Beats'' counts
designs with $J$ below the best constriction ($2.2\times10^{-4}$). Max $|T-1|$ is the worst case over $W$ for the best design in the
group. IQR is the interquartile range.}
\label{tab:design}
\begin{adjustbox}{max width=\textwidth}\begin{tabular}{@{}lcccc@{}}
\toprule
Design & $n$ & median $J$ [IQR or range] & beats & max $|T-1|$ (best) \\
\midrule
Plain wire & -- & 1.0 & -- & 1.000 \\
Best of 45 constrictions & -- & $2.2\times10^{-4}$ & -- & 0.021 \\
Random search, 300 samples (best) & -- & 0.83 & no & 0.963 \\
\midrule
\multicolumn{5}{@{}l}{\emph{Exploratory (E5)}}\\
Exact gradient, v1 & 5 & $4.3\times10^{-4}$ [$2.9$--$8.7\times10^{-4}$] & 0/5 & 0.044 \\
Mass dropped, v1 & 5 & $3.0\times10^{-4}$ [$2.3$--$7.4\times10^{-4}$] & 0/5 & 0.040 \\
Exact gradient, v2 & 5 & $7.1\times10^{-5}$ [$4.2\times10^{-5}$--$2.3\times10^{-4}$] & 4/5 & 0.016 \\
Mass dropped, v2 & 5 & $7.6\times10^{-5}$ [$2.9\times10^{-5}$--$1.3\times10^{-4}$] & 5/5 & 0.012 \\
Exact gradient, random start, v1 & 2 & $1.0\times10^{-5}$, $3.4\times10^{-4}$ & 1/2 & 0.009 \\
\midrule
\multicolumn{5}{@{}l}{\emph{Confirmatory (E5c, schedule v2 frozen, seeds 100--119)}}\\
\textbf{Exact gradient} & 20 & $5.1\times10^{-5}$ [$4.0$--$6.2\times10^{-5}$] & \textbf{20/20} & 0.010 \\
\textbf{Mass dropped} & 20 & $4.1\times10^{-5}$ [$3.0$--$4.7\times10^{-5}$] & \textbf{20/20} & 0.011 \\
\bottomrule
\end{tabular}\end{adjustbox}
\end{table}

\begin{figure}[htbp]
\centering
\includegraphics[width=0.95\textwidth]{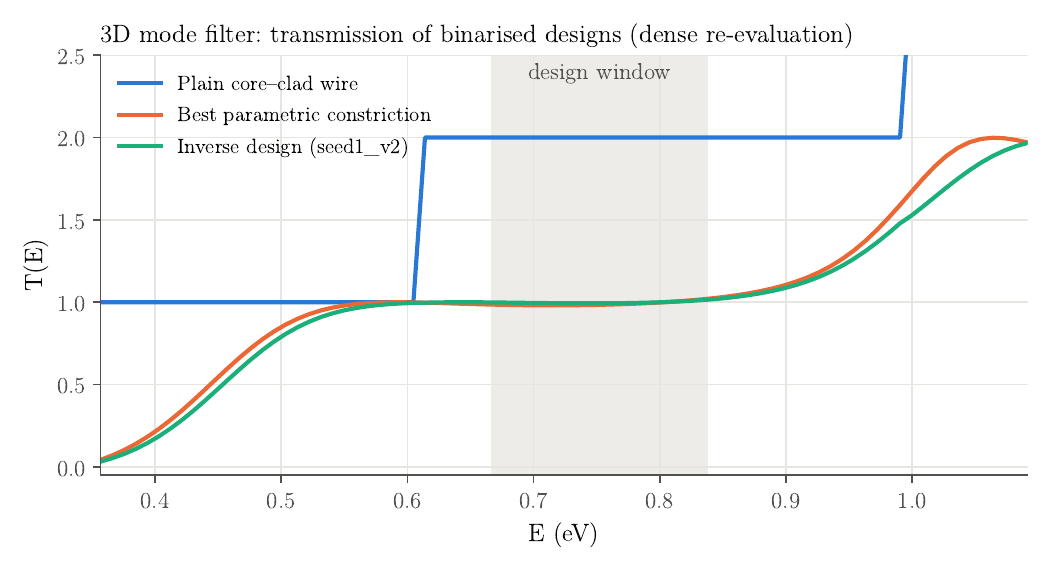}
\caption{Transmission of the plain wire, the best constriction and the best exact-gradient v2 design (seed 1), with
binarised designs re-evaluated by the dense oracle. The shaded band is the design window $W$.}
\label{fig:T}
\end{figure}

\begin{figure}[htbp]
\centering
\includegraphics[width=\textwidth]{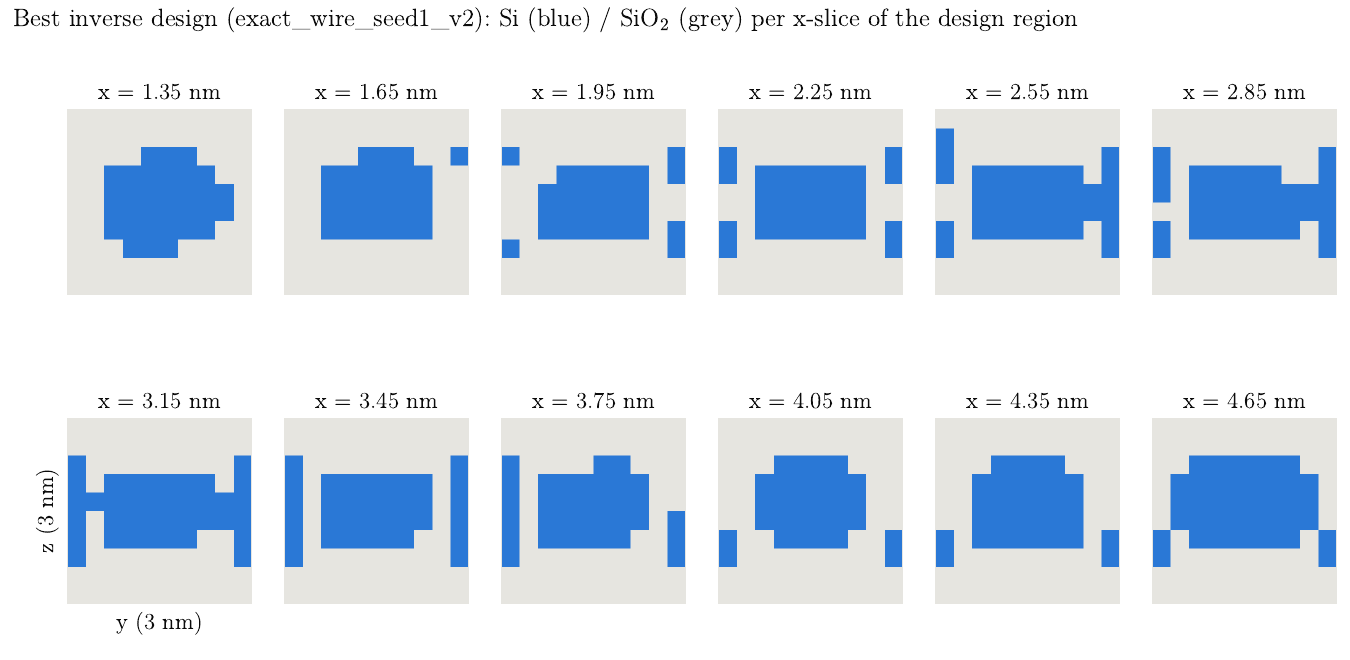}
\caption{Best exact-gradient v2 design (seed 1), shown slice by slice along $x$ through the design region (blue: Si, grey:
\SiO; each panel is the $3\times3$\,nm cross-section). The core is narrowed in $z$ throughout. The isolated Si cells next to the outer
walls have a negligible effect on $T$.}
\label{fig:slices}
\end{figure}

\begin{figure}[htbp]
\centering
\includegraphics[width=0.9\textwidth]{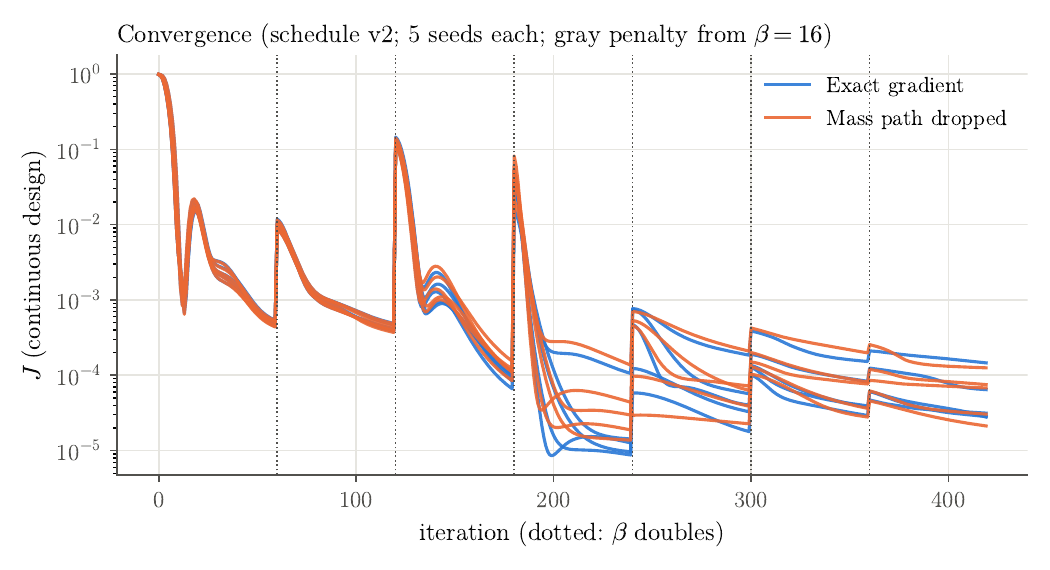}
\caption{Objective of the continuous design against iteration under schedule v2 (5 seeds per arm). The jumps occur where $\beta$ doubles.
The exact and mass-dropped arms are indistinguishable at this level.}
\label{fig:conv}
\end{figure}

\paragraph{Results} Under schedule v1 about 9\% of the design remained at intermediate density, and rounding to pure Si or \SiO\ degraded $J$ by
5--20$\times$, so that no v1 design beat the baseline. Schedule v2 reduces the intermediate fraction to about 1\%. In the confirmatory runs
(Table~\ref{tab:design}) \emph{all 40} rounded designs beat the best constriction. The exact-gradient median is $J=5.1\times10^{-5}$, $4.4\times$
below the baseline, and the median worst-case deviation is $|T-1|=1.6\%$, compared with 2.1\% for the baseline. Against a strong hand-designed
baseline, the improvement is consistent but modest in absolute terms. Random search fails (best $J=0.83$), which shows that gradient information
is required in this 1200-variable problem. The mass-dropped arm reaches a median of $4.1\times10^{-5}$ and is \emph{better} in 15 of 20 pairs
(median paired ratio $J_{\rm exact}/J_{\rm dropped}=1.19$, 95\% CI 1.03--1.42; sign test $p=0.041$, Wilcoxon $p=0.076$, both unadjusted). The
difference is marginal and does not favour the exact gradient.

\paragraph{Structure of the designs} The blocked channel is the one excited along $z$, the heavy-mass direction of Si ($m_z=0.9$). All successful
designs narrow the Si core along $z$ within the design region, which raises the opening energy of that channel above $W$ while leaving the
fundamental channel open (Figs.~\ref{fig:T}, \ref{fig:slices}). The mass-dropped designs converge to tapered versions of the hand-designed
constriction (about 320 Si cells), and the taper accounts for their lower reflection. The exact-gradient designs are less regular (about 400 Si
cells) and contain isolated Si cells next to the outer walls, where they have negligible influence; the design problem thus has many
near-equivalent solutions. The designs are 92--98\% mirror symmetric, although symmetry is not imposed.

\subsubsection{Study B: interface positions and alloy composition in a resonant-tunnelling nanowire}
\label{sec:rtd}

\paragraph{Problem} The device is an Al$_x$Ga$_{1-x}$As core--shell nanowire with an $8\times8$\,nm cross-section ($8\times8$ cells of 1\,nm, hard
outer walls), a $4\times4$\,nm GaAs core and an Al$_{0.3}$Ga$_{0.7}$As shell. The leads are the same wire; since their $x$-mass varies across the
cross-section, they use the diagonal-hop solver and its derivative. We use the common interpolations $m^*(x)=0.067+0.083x$ and
$U(x)=0.6\times1.247x$\,eV for $x\le0.45$ \cite{adachi1985}. The 60\% share of the band-gap difference assigned to the conduction band is an
assumption, and the parameters are illustrative rather than calibrated. Along $x$ the device consists of a 2\,nm spacer, barrier 1 (3 cells,
composition $x_{b1}$ over the whole cross-section), a well (5 cells, with a core composition graded cell by cell, $x_{w,1..5}$, and an unchanged
shell), barrier 2 (3 cells, $x_{b2}$) and a 2\,nm spacer. The layer thicknesses $L_{b1},L_w,L_{b2}$ are design variables; displacing an interface
changes the mesh, and its derivative is the cell-width derivative of Eq.~\eqref{eq:interface}. With the 7 compositions, the design has 10
continuous variables, bounded by sigmoids ($L_b\in[1.5,6]$\,nm, $L_w\in[3,10]$\,nm, $x\in[0,0.45]$). The first two lead channels open at 0.196 and
0.472\,eV. The nominal device ($L_b=3$\,nm at $x=0.3$, $L_w=5$\,nm of GaAs) has a resonance at 0.429\,eV with a half-width at half-maximum (HWHM)
of 35\,meV. The target, fixed before any run, is a Lorentzian resonance at $E^\star=0.337$\,eV with a HWHM of 10\,meV, which requires moving the
resonance down by 91\,meV and narrowing it by a factor of 3.5. The objective $J$ is the mean squared deviation from the target at 16 energies
within $E^\star\pm5\Gamma^\star$ and 8 further energies in the single-channel window.

\paragraph{Protocol (E6, fixed before any run)} Four arms (exact, mass dropped, geometry frozen, potential only) are run with 20 seeds each. A
seed fixes the initial design, drawn from a standard normal distribution in the free variables, and is shared by all arms. Optimisation uses Adam
with learning rate 0.05 for 150 iterations. A fifth arm uses central finite differences through the same forward model (5 seeds) as a cost
reference. At a random design, the exact gradient agrees with finite differences computed with the dense oracle to $2.3\times10^{-10}$, while the
mass-dropped, geometry-frozen and potential-only gradients differ from it by 17\%, 26\% and 31\% in norm.

\begin{table}[htbp]
\centering\normalsize
\caption{Study B results (dense-oracle $J$ of the final designs; 20 seeds shared by all arms). ``Paired ratio'' is
$\exp(\operatorname{median}_s\log(J_{{\rm arm},s}/J_{{\rm exact},s}))$ with its bootstrap 95\% CI; values ${>}1$ mean the exact arm is better.
It differs from the ratio of group medians. Wilcoxon and sign-test $p$ values are two-sided and Holm-adjusted over the three
comparisons. MW is the protocol's (unpaired) Mann--Whitney test.}
\label{tab:rtd}
\setlength{\tabcolsep}{3pt}\small
\begin{adjustbox}{max width=\textwidth}\begin{tabular}{@{}lccccccc@{}}
\toprule
Arm & median $J$ & paired ratio [CI] & exact better & Wilcoxon $p$ & sign $p$ & MW $p$ & time / evals \\
\midrule
\textbf{Exact} & $3.0\times10^{-3}$ & -- & -- & -- & -- & -- & 55\,s / 150 \\
Mass dropped & $3.0\times10^{-3}$ & 1.02 [1.01, 1.04] & 16/20 & $3.7\times10^{-3}$ & 0.012 & 0.88 & 55\,s / 150 \\
Geometry frozen & $5.7\times10^{-3}$ & 3.3 [1.7, 5.0] & 20/20 & $5.7\times10^{-6}$ & $5.7\times10^{-6}$ & $3.5\times10^{-6}$ & 55\,s / 150 \\
Potential only & $5.7\times10^{-3}$ & 3.5 [1.8, 5.2] & 20/20 & $5.7\times10^{-6}$ & $5.7\times10^{-6}$ & $3.5\times10^{-6}$ & 54\,s / 150 \\
FD ($n=5$) & $3.1\times10^{-3}$ & 1.000 & -- & -- & -- & -- & 318\,s / 3150 \\
\bottomrule
\end{tabular}\end{adjustbox}
\end{table}

\begin{figure}[htbp]
\centering
\includegraphics[width=\textwidth]{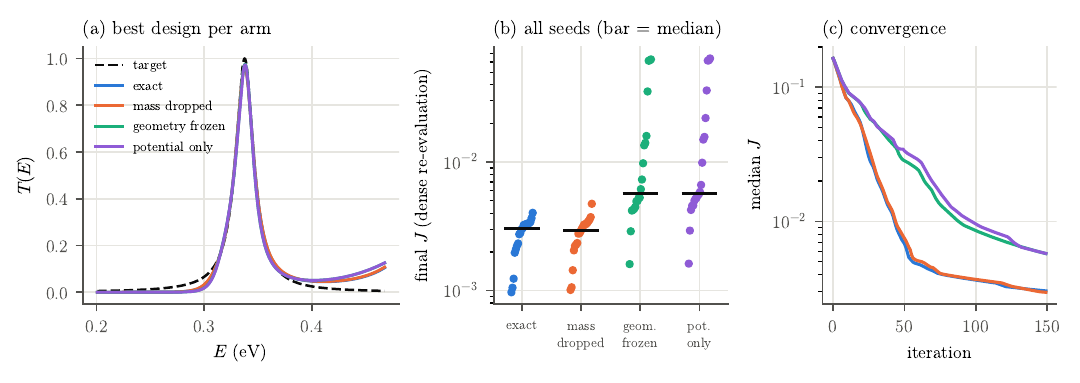}
\caption{Study B. (a)~Transmission of the best design per arm (dense oracle) against the Lorentzian target. All arms place the
resonance at the target. The residual misfit is in the tails, which the target shape does not allow the device to match.
(b)~Final $J$ for every seed. (c)~Median objective against iteration. Without geometry derivatives (``geom.\ frozen'', ``pot.\ only'')
the optimisation is slower and stalls higher (group-median ratio 1.9; median paired ratio 3.3--3.5).}
\label{fig:rtd}
\end{figure}

\paragraph{Results} The study yields three findings (Table~\ref{tab:rtd}, Fig.~\ref{fig:rtd}). First, allowing the interfaces to move improves
the designs. Across the 20 paired seeds the median $J$ decreases from $5.7\times10^{-3}$ with frozen geometry to $3.0\times10^{-3}$ with the exact
gradient. The ratio of group medians is 1.9, whereas the median of the paired per-seed ratios is 3.3 (95\% CI 1.7--5.0). The exact arm is better in all 20 pairs (Holm-adjusted Wilcoxon and sign-test
$p=5.7\times10^{-6}$; the unadjusted exact sign test gives $p=2/2^{20}=1.9\times10^{-6}$), and the worst frozen-geometry run is $16\times$ worse than
the worst exact run. Second, the analytic geometry gradients reach the same designs as finite differences at a fraction of the cost. Finite
differences over the same 10 variables give final values of $J$ within $6\times10^{-10}$ relative for all 5 seeds, at $5.7\times$ the wall time and
$21\times$ the number of forward evaluations, and their cost grows linearly with the number of variables; with 5 seeds this arm serves as a cost
reference rather than a statistical comparison. Third, the exact mass derivatives have a consistent but negligible effect. Despite a 17\% gradient
error, the mass-dropped arm is worse in 16 of 20 pairs (Wilcoxon $p=3.7\times10^{-3}$ after Holm correction) but only by 2\% (median paired ratio
1.02, CI 1.01--1.04).

The best exact and mass-dropped designs coincide: $L_{b1}=3.5$, $L_w=8.4$, $L_{b2}=2.6$\,nm, with an Al-rich region ($x\approx0.4$) in the middle of
the well that effectively divides it into two coupled sub-wells. The optimiser thus arrives at a structure qualitatively different from the
nominal double barrier. Only one exact-gradient seed reaches $J<10^{-3}$, because a single resonance of this device cannot reproduce the Lorentzian
tails near the opening of the second channel (Fig.~\ref{fig:rtd}a).

\subsubsection{Interpretation of the ablations}
\label{sec:ablation}

Because the arms do not all search the same design space, each comparison addresses a different question (Table~\ref{tab:ablation}).

\begin{table}[htbp]
\centering\normalsize
\caption{What each comparison establishes (Study B unless stated otherwise).}
\label{tab:ablation}
\begin{adjustbox}{max width=\textwidth}\begin{tabular}{@{}p{0.2\textwidth}p{0.36\textwidth}p{0.38\textwidth}@{}}
\toprule
Comparison & What it establishes & Evidence \\
\midrule
Exact vs.\ geometry frozen & The value of letting the optimiser move interfaces, which our geometry derivatives make possible & 20/20 pairs, paired ratio 3.3 [1.7, 5.0], $p_{\rm Holm}=5.7\times10^{-6}$ \\
Exact vs.\ mass dropped & The value of exact mass derivatives, on the \emph{same} design space & B: 16/20, ratio 1.02 [1.01, 1.04]; A (E5c): exact worse in 15/20, ratio 0.84 [0.70, 0.97] \\
Exact vs.\ potential only & The combined value of the material and geometry derivative classes over the classical sensitivity & 20/20 pairs, ratio 3.5 [1.8, 5.2] \\
Exact vs.\ finite differences & The computational advantage of analytic geometry gradients on the same design space & identical designs; $5.7\times$ time, $21\times$ forward evaluations ($n=5$, cost reference) \\
\bottomrule
\end{tabular}\end{adjustbox}
\end{table}

The comparisons support two conclusions within the tested settings. Geometry derivatives change the outcome: they make interface positions
accessible to gradient-based optimisation, which improved the designs consistently and substantially, at a cost independent of the number of
variables. The exact mass derivatives, although verified to rounding error, changed the outcomes negligibly when omitted, despite gradient errors
of 8--17\%. In Study B the exact arm was better by 2\%; in Study A the mass-dropped arm was marginally better, which we attribute to its convergence
to a different, tapered family of designs rather than to a better gradient. We interpret this as robustness of first-order optimisers to moderate
gradient errors in these two problems, not as evidence that mass derivatives are never needed; problems in which the mass contrast itself is the
design target have not been tested. The exact mass derivatives remain necessary for a correct gradient, which matters for convergence tests,
sensitivity analysis and second-order optimisers.

\section{Discussion}
\label{sec:discussion}

\subsection{Limitations}

\begin{itemize}[leftmargin=*,itemsep=1pt,topsep=2pt]
\item \textbf{Scale.} Dense slice factorisations cost $O(\Nx M^3)$. All results use $M\le400$ (the design studies $M\le100$), and
  device-scale cross-sections require structured slice solvers or GPUs (Sec.~\ref{sec:costmodel}).
\item \textbf{Model.} The model describes coherent, single-band, effective-mass transport without self-consistent electrostatics or scattering, and
  the objectives are restricted to transmission. It is limited to orthogonal meshes, diagonal mass tensors, $x$-periodic leads with one cell per
  period and zero magnetic field. Study B uses illustrative alloy parameters.
\item \textbf{Design studies.} The cross-sections are small, 12--24 energies are used, there are no robustness or fabrication constraints, and only
  first-order optimisation is considered. In Study A the baseline was chosen with knowledge of the mode structure, and schedule v2 was selected
  after v1 had been seen and is supported only by the confirmatory runs. In Study B the target is not exactly realisable.
\item \textbf{Reconstruction study.} It depends on assumptions A1--A5, and two cross-section levels do not permit a firm extrapolation.
\end{itemize}

\subsection{Future work}
In order of priority, future work should address (1)~design problems in which the mass contrast itself is the target, to determine whether mass
derivatives ever change the outcome; (2)~structured slice solvers and GPU batching for device-scale cross-sections; (3)~binomial checkpointing; and
(4)~self-consistent electrostatics with its adjoint, together with objectives based on current or charge density.

\section{Code and data availability}
\label{sec:code}

The code, raw data and the scripts that generate every table and figure are available at
\url{https://github.com/eshwarRA/diff-negf-3d}.

\paragraph{Software} Python 3.13.18, NumPy 2.5.3, SciPy 1.18.1, PyTorch 2.15.0 and Matplotlib 3.11.2, with complex128
arithmetic throughout. The exact versions are pinned in \code{requirements-3d.txt}.

\paragraph{Contents} The repository contains the library \code{diffnegf3d} (mesh, materials,
FV assembly, leads, dense oracle, RGF, differentiable assembly, adjoints, $Q_1$ FE reference, parity sectors), the full test
suite (including the upstream 1D suite), every benchmark script with its raw CSV/JSON output and per-run metadata
(commit, versions, host, command), the protocols that were fixed before the confirmatory runs, and a step-by-step guide (\code{REPRODUCE\_3D.md}) that maps each table and figure to one command,
its raw output and its runtime. The upstream 1D code \cite{diffnegf} is MIT licensed.

\begin{table}[H]
\centering\small
\begin{tabular}{@{}p{0.30\textwidth}p{0.66\textwidth}@{}}
\toprule
Result & Script (paths from the repository root) \\
\midrule
Fig.~\ref{fig:overview} & \code{docs/make\_method\_figure.py --paper} \\
Fig.~\ref{fig:verif}, Table~\ref{tab:verif} & \code{benchmarks/stage1\_fv\_verification.py},\newline \code{benchmarks/stage2\_lead\_accuracy.py},\newline \code{benchmarks/paper\_figures.py}; \code{tests/} \\
Forward scaling (Sec.~\ref{sec:costmodel}) & \code{benchmarks/stage2\_rgf\_scaling.py} \\
Table~\ref{tab:mem} & \code{benchmarks/stage3\_adjoint\_cost.py} \\
Fig.~\ref{fig:mem}, Table~\ref{tab:ckpt} & \code{benchmarks/stage3c\_checkpoint.py},\newline \code{benchmarks/paper\_figures.py} \\
Fig.~\ref{fig:mos}, Tables~\ref{tab:mos1}--\ref{tab:mos2} & \code{benchmarks/mosallanejad2025/}:\newline \code{eigen\_references}, \code{transport}, \code{analyze}, \code{figures} \\
Figs.~\ref{fig:T}--\ref{fig:conv}, Table~\ref{tab:design} & \code{benchmarks/inverse\_design\_3d/}:\newline \code{mode\_filter}, \code{confirmatory}, \code{summarize}, \code{figures} \\
Fig.~\ref{fig:rtd}, Tables~\ref{tab:rtd}--\ref{tab:ablation} & \code{benchmarks/heterostructure\_design/}:\newline \code{rtd\_design}, \code{figures} \\
Paired statistics & \code{benchmarks/paired\_stats.py} \\
Library example & \code{examples/quickstart.py} \\
\bottomrule
\end{tabular}
\end{table}

\section{Conclusion}
\label{sec:conclusion}

Extending differentiable NEGF from one dimension to three-dimensional effective-mass devices requires more than replacing scalars by
matrices. Variable masses and moving interfaces have to be discretised conservatively and differentiated through a nonlinear assembly;
multichannel and heterogeneous leads need exact solutions whose derivatives remain well defined at degeneracies; mismatched contacts need a
corrected surface layer; and the memory of the backward pass has to be controlled. With these elements in place, the transmission of a 3D
finite-volume model can be differentiated exactly with respect to its material, geometric, lead and coupling parameters, and the resulting
gradients agree with independent finite differences. In the two design studies the geometry derivatives were the decisive addition, whereas the
exact mass derivatives mattered for correctness but not, so far, for the quality of the designs. The reconstruction of published 3D FV-NEGF examples showed
that their resonance positions are strongly mesh sensitive.

\end{document}